%% file: iclr2027_conference.tex
\documentclass{article} % For LaTeX2e
\usepackage{iclr2027_conference,times}

\usepackage{nicefrac}       % compact symbols for 1/2, etc.
\usepackage{microtype}      % microtypography

\usepackage{amsfonts}       % blackboard math symbols
\usepackage{amssymb}
\usepackage{etoc}
\usepackage{pifont}
\usepackage{enumitem}

\input{math_commands.tex}

\usepackage{amsmath}
\usepackage{amsthm}

\newtheorem{proposition}{Proposition}

\usepackage{booktabs}       % professional-quality tables
\usepackage{multirow}
\usepackage{colortbl}

\usepackage{algorithm}
\usepackage{algpseudocode}

\usepackage{natbib}

\usepackage{graphicx}
\usepackage{subcaption}
\usepackage{wrapfig}
\usepackage{float}
\usepackage[dvipsnames,table]{xcolor}

\usepackage{hyperref}
\usepackage{url}

\hypersetup{
  breaklinks,
  colorlinks,
  linkcolor = BrickRed,
  citecolor = RoyalBlue,% using the ICML blue
  urlcolor  = WildStrawberry,
}

\title{\ourmethodshort: Robust Test-Time Refinement with Unknown Priors for Vision-Language Models}

\author{%
  \normalfont
  \begin{tabular}[t]{@{}p{0.47\textwidth}p{0.47\textwidth}@{}}
    \textbf{DoYoung Kim}         & \textbf{Changkyu Choi} \\
    Sungkyunkwan University      & University of Oslo \\
    \texttt{kacel33@skku.edu}    & \texttt{changkyc@ifi.uio.no} \\[1.2em]
    \textbf{Adín Ramírez Rivera} & \textbf{Jee-Hyong Lee}\thanks{Corresponding author.} \\
    University of Oslo           & Sungkyunkwan University \\
    \texttt{adinr@ifi.uio.no}    & \texttt{john@skku.edu} \\
  \end{tabular}%
}

\newif\ifrevmarkup \revmarkupfalse
\ifrevmarkup

\else

\fi

\iclrfinalcopy % Uncomment for camera-ready version, but NOT for submission.
\begin{document}

\newcommand{\ourmethodshort}{RoAR}
\newcommand{\ourmethodlong}{Robust Anchored Refinement}

\maketitle

\begin{abstract} 
Test-time adaptation improves the zero-shot predictions of vision-language models using only the unlabeled test pool, and its gains are measured on pools whose priors are fixed: classes are roughly balanced, every class in the label set is present, and every image belongs to the label set. A deployed model receives a pool whose priors are unknown. We show that strong gains on the original benchmark pools need not persist when their class composition changes. The strongest evaluated baseline on the original pools falls below zero-shot in mean accuracy at the strongest tested level of class imbalance, class absence, and open-set contamination. We release an evaluation protocol that turns the class composition of a test pool into controlled prior axes, and we propose \textbf{\ourmethodshort{}} (\ourmethodlong{}), a transductive test-time refinement for pools with unknown priors. It pairs a vision-language model with a self-supervised encoder, screens potentially unknown images before aggregation, and holds a selectively reweighted zero-shot anchor fixed during refinement. In two-view pooling, anchor confidence sets the total prototype exponent, while geometric scores determine the relative weights of the prototype views. With a single configuration shared across all datasets and prior settings, \ourmethodshort{} matches the strongest existing method on the original pools, improving over zero-shot by 7.7 percentage points on ImageNet and ten cross-domain datasets. Under severe class imbalance or absent classes, where that method drops below zero-shot, \ourmethodshort{} outperforms it by about 8 percentage points.
\end{abstract}

\vspace{-8pt}
\input{sec/01_intro}
\vspace{-8pt}
\input{sec/02_motivation}
\vspace{-8pt}
\input{sec/04_method}
\vspace{-8pt}
\input{sec/05_experiment}
\vspace{-8pt}
\input{sec/03_related_work}
\vspace{-8pt}
\input{sec/06_conclusion}

\newpage
\subsection*{AI use statement}

In this work, we used generative AI tools to help develop the conceptual framework, to assist in the writing of proofs, to provide feedback on research
methodology and experiments, to assist in interpreting results, to implement methods, and to assist with translation. We have not used generative AI tools
to formulate mathematical claims, provide critical ingredients for proving mathematical claims, propose or refine hypotheses, design research methodology
or experiments, or clean or reformat datasets, and the generation of synthetic data sets and qualitative and thematic data analysis are not applicable to this work. Additionally, we used generative AI tools to edit the text for clarity and consistency and to adjust LaTeX formatting. We have reviewed all AI-assisted work. The conceptual framework and all definitions were revised and finalized by the authors, every step of the proofs was checked by the authors, AI-assisted code was reviewed and tested by the authors, all reported results were reproduced with the final code, and translated text was reviewed by the authors for technical accuracy. We take responsibility for the final content of this work, including text, claims or artifacts produced with the aid of
generative AI.

\bibliography{iclr2027_conference}
\bibliographystyle{iclr2027_conference}

\newpage
\input{sec/07_appendix}

\end{document}

%% file: math_commands.tex
\usepackage{amsmath,amsfonts,bm}

\def\eqref#1{equation~\ref{#1}}
\def\1{\bm{1}}

\def\re{{\textnormal{e}}}

\DeclareMathAlphabet{\mathsfit}{\encodingdefault}{\sfdefault}{m}{sl}
\SetMathAlphabet{\mathsfit}{bold}{\encodingdefault}{\sfdefault}{bx}{n}

%% file: sec/01_intro.tex
\section{Introduction}
\label{sec:intro}
\vspace{-4pt}
Test-time adaptation (TTA) refines the zero-shot predictions of vision-language models (VLMs) using only unlabeled test images, and recent methods report steady gains. Online methods estimate class-conditional statistics from the test stream~\citep{dai2025free, zhang2025backpropagation, zhou2025bayesian, han2024dota}, and transductive methods classify the whole test pool jointly~\citep{saha2025generate,zanella2024boosting}. These gains, however, are measured on benchmark test sets whose priors are fixed and known in advance, and a deployed model receives no such guarantee. 
But where do their gains come from, and do they persist when the priors of the test pool change?
\vspace{-4pt}

Most of these methods draw correction evidence from the VLM's own embedding space, and progress has been uneven. TTA-VLM~\citep{sheng2025illusion} re-evaluates fifteen methods under a unified protocol and finds limited improvements over early prompt tuning~\citep{shu2022test} and less consistent gains on SigLIP~\citep{zhai2023sigmoid}.
To address this inconsistency, recent methods, such as SOTA~\citep{hu2026sota} and COSMIC~\citep{huang2025cosmic}, draw on complementary visual representations. They combine their VLMs with pretrained DINOv2~\citep{oquab2023dinov2}, a self-supervised encoder, and obtain substantial out-of-distribution gains. 
However, they remain untested whether this additional evidence survives changes in the test pool without requiring a new configuration for each setting.
\vspace{-4pt}

\begin{figure}[t]
\centering
\vspace{-8pt}
\includegraphics[width=0.9\linewidth]{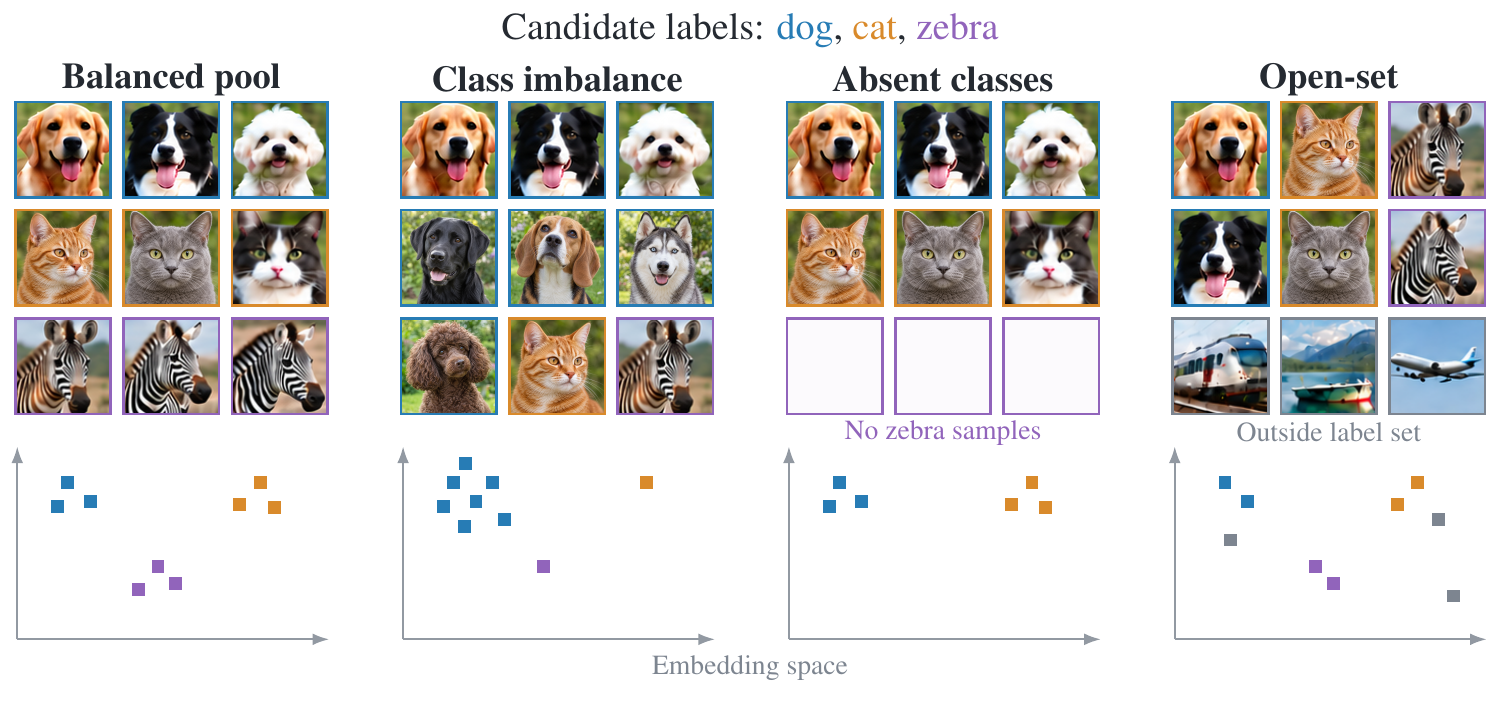}
\vspace{-8pt}
\caption{\footnotesize {\textbf{Test pools under unknown priors.}
All four pools share the candidate label set $\mathcal{Y}=\{$dog, cat, zebra$\}$ and differ only in their prior $(\mathcal{P},\pi,\varepsilon)$ (Sec.~\ref{sec:motivation}).
Each image is outlined by its true class (grey: outside $\mathcal{Y}$), and the bottom row places the same images in a schematic embedding space.
\textbf{Balanced pool:} the benchmark setting, in which every candidate class appears in roughly equal proportion and every image belongs to $\mathcal{Y}$.
\textbf{Class imbalance:} the known-class prior $\pi$ is skewed, here seven dogs against one cat and one zebra.
\textbf{Absent classes:} zebra stays in the label set but has no images in the pool, so $\mathcal{P}\subsetneq\mathcal{Y}$.
\textbf{Open-set:} a third of the pool (a train, a boat, and an airplane) lies outside $\mathcal{Y}$, so $\varepsilon>0$, yet closed-set zero-shot inference still labels each of these images as dog, cat, or zebra.
Methods built around the balanced pool can then impose wrong class frequencies, assign predictions to the absent class, or absorb unknown images into the class statistics they estimate from the pool.
The deployed model sees only the unlabeled pool and is not told which of these settings, or which combination of them, applies.}}
\vspace{-20pt}
\label{fig:teaser}
\end{figure}

At deployment, the class frequencies may be skewed (class imbalance), some classes in the candidate label set may never appear (absent classes), and some images may belong to no candidate class, which we call \emph{unknown} images (open-set pools), as illustrated in Figure~\ref{fig:teaser}. 
These deployment conditions can undermine existing mechanisms developed for TTA. 
For example, fixed balancing constraints can impose incorrect class frequencies, while confidence-filtered caches can still admit erroneous predictions on unknown images. Dataset-specific settings offer no assurance that gains will persist without retuning. 
In our evaluation (see Figure~\ref{fig:motivation}), even the strongest baseline on the class-balanced test pools falls below zero-shot under these deployment conditions. 
These results highlight the need for robustness to unknown class priors beyond balanced test pools.
\vspace{-4pt}
%even the strongest baseline on the class-balanced test pools falls below zero-shot under such deployment conditions. This implies that Strong gains on the balanced pool need not imply robustness to unknown priors.

To enhance this robustness, we propose \textbf{\ourmethodshort{}} (\ourmethodlong{}), a test-time refinement for VLMs under unknown priors. The VLM supplies the zero-shot predictions, while a complementary self-supervised encoder supplies pool-derived prototype predictions. We form an anchor from the zero-shot predictions, reweight it once when predictions on the retained pool are concentrated, and hold it fixed throughout prototype refinement. 
In two-view pooling, anchor confidence sets the total prototype exponent, while geometric scores allocate it between the raw and residual views. 
When neither view has positive strength, a whitened view is used if pseudo-label coverage is sufficient, and otherwise the output is the anchor. 
Images that may belong to none of the candidate classes are screened before aggregation.
% and handled separately thereafter.
No information about the prior is supplied, and one configuration is fixed across all evaluated datasets and prior settings.
\vspace{-4pt}
%To enhance this robustness, we propose \textbf{\ourmethodshort{}} (\ourmethodlong{}), a test-time refinement for VLMs under unknown priors. The VLM supplies the zero-shot predictions, while a complementary self-supervised encoder supplies pool-derived prototype predictions. 
%Images that may belong to none of the candidate classes are screened before aggregation and handled separately thereafter.
%Potentially unknown images are screened before aggregation. 
%We form an anchor from the zero-shot predictions, reweight it once when predictions on the retained pool are concentrated, and hold it fixed throughout prototype refinement. In two-view pooling, anchor confidence sets the total prototype exponent, while geometric scores allocate it between the raw and residual views. When neither view has positive strength, a whitened view is used if pseudo-label coverage is sufficient, and otherwise the output is the anchor. No information about the prior is supplied, and one configuration is fixed across all evaluated datasets and prior settings.

Our contributions are: 
\vspace{-4pt}
\begin{itemize}[nosep, wide, topsep=0pt]
    \item \textbf{Evaluation under controlled priors.} An evaluation protocol that turns the class composition of a test pool into controlled prior axes, with the three-axis pool construction, draws, and seeds released so that any method can be tested under the same prior settings.
    \item \textbf{Gains depend on the test-pool prior.} The finding that strong gains on the original pools do not ensure robustness to changes in pool composition, with the strongest evaluated baseline falling below zero-shot in mean accuracy at the strongest tested level of each axis.
    \item \textbf{Robust refinement with one configuration.} \ourmethodshort{}, which on ImageNet and ten cross-domain datasets is on par with the strongest baseline on the original pools, improving mean accuracy over zero-shot by 7.7 percentage points, and leads it by about 8 percentage points at the strongest level of the two class axes.
\end{itemize}
%\textbf{(1)}~an evaluation protocol that turns the class composition of a test pool into controlled prior axes, with the three-axis pool construction, draws, and seeds released so that any method can be tested under the same prior settings. \textbf{(2)}~The finding that strong gains on the original pools do not ensure robustness to changes in pool composition, with the strongest evaluated baseline falling below zero-shot in mean accuracy at the strongest tested level of each axis. \textbf{(3)}~\ourmethodshort{}, which on ImageNet and ten cross-domain datasets is on par with the strongest baseline on the original pools, improving mean accuracy over zero-shot by 7.7 percentage points, and leads it by about 8 points at the strongest level of the two class axes.

%% file: sec/02_motivation.tex
\section{Where do test-time gains go when the pool changes?}
\label{sec:motivation}
\vspace{-6pt}

\paragraph{Test-pool priors.}
Let $\mathcal{Y}=\{y_1,\dots,y_C\}$ be the candidate label set and
$\mathcal{X}=\{x_1,\dots,x_N\}$ an unlabeled test pool.
An image is \emph{known} if its true class belongs to $\mathcal{Y}$ and
\emph{unknown} otherwise. We describe the class composition of a pool by three quantities, which together form its \emph{prior}.
The \emph{present set} $\mathcal{P}\subseteq\mathcal{Y}$ contains the candidate
classes represented in the pool, the \emph{known-class prior} $\pi$ gives their
relative frequencies among known images, and the \emph{unknown fraction}
$\varepsilon$ is the share of unknown images. Class imbalance corresponds to a
non-uniform $\pi$, absent classes give $\mathcal{P}\subsetneq\mathcal{Y}$, and
open-set pools have $\varepsilon>0$. Unknown images have no correct answer in
$\mathcal{Y}$, yet closed-set zero-shot inference still assigns them a candidate
label. They can therefore supply misleading evidence to methods that aggregate
predictions across images.
\vspace{-4pt}

None of $\mathcal{P}$, $\pi$, or $\varepsilon$ is a property of an individual
image, so the pool is the smallest unit at which the prior can be specified,
varied, or evaluated. Our protocol therefore defines every setting at the pool level and scores each pool as a whole, on the known images, with a rejected known image counted as an error. Online and
transductive methods are evaluated on the same pools and by the same metric. An
online method consumes each pool as a stream in a fixed random order per draw,
and both families appear among our baselines, with OnZeta~\citep{qian2024online} and ADAPT~\citep{zhang2025backpropagation} online and
TransCLIP~\citep{zanella2024boosting}, StatA~\citep{zanella2025realistic}, and SOTA~\citep{hu2026sota} transductive (Table~\ref{tab:mechanisms}). This
equalizes the evaluation, not the information available. \ourmethodshort{} is transductive
and observes $\mathcal{X}$ jointly. It
receives no target labels, no information about the prior, and no per-dataset tuning.
\vspace{-8pt}

\begin{figure}[tb]
\centering
\includegraphics[width=0.9\linewidth]{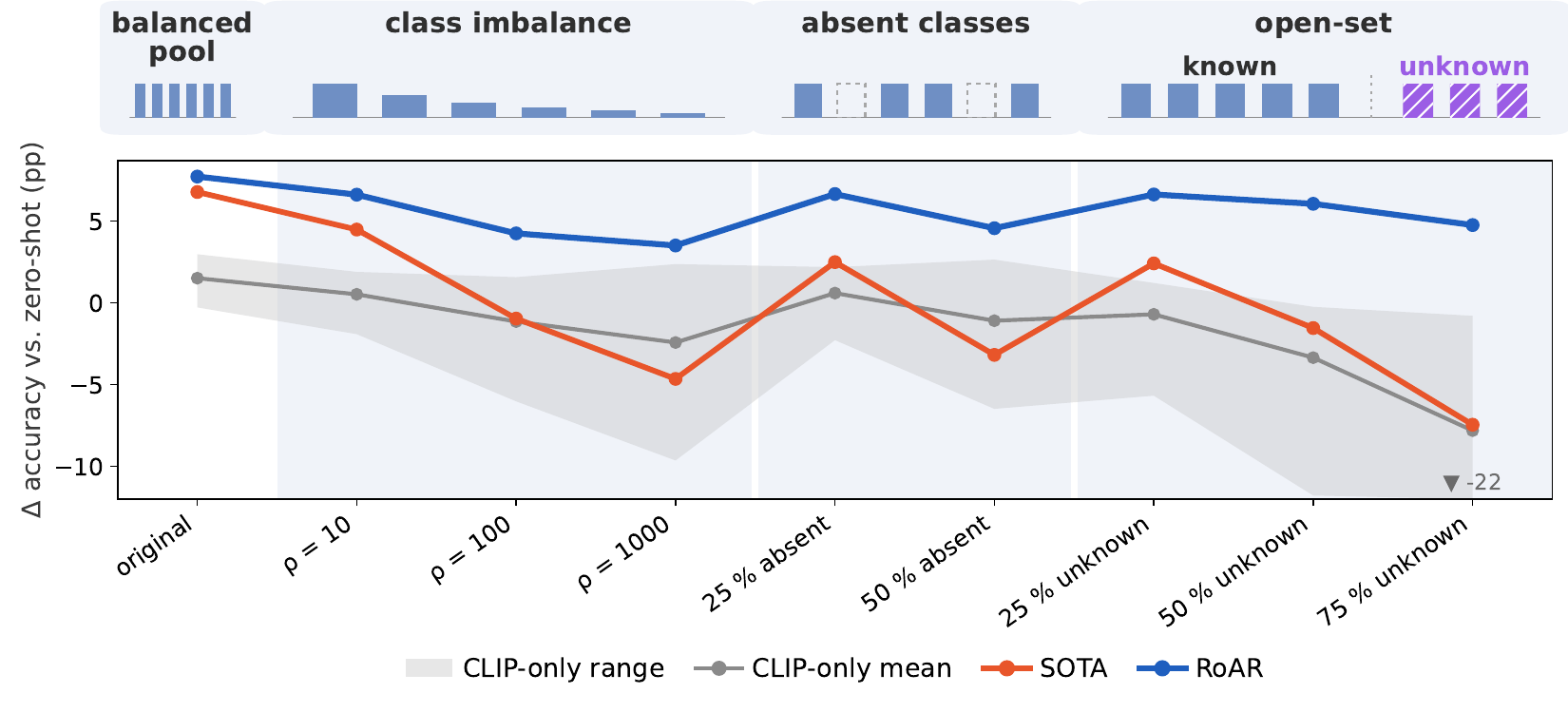}
\vspace{-12pt}
\caption{\footnotesize {\textbf{Adaptation gains depend on the test-pool prior.}
Accuracy change over CLIP~\citep{radford2021learning} zero-shot in percentage points, averaged over ImageNet~\citep{deng2009imagenet} and ten cross-domain datasets: Caltech101~\citep{fei2004learning}, Oxford Pets~\citep{parkhi2012cats}, Stanford Cars~\citep{krause20133d}, Flowers102~\citep{nilsback2008automated}, Food101~\citep{bossard2014food}, FGVC Aircraft~\citep{maji2013fine}, SUN397~\citep{xiao2010sun}, DTD~\citep{cimpoi2014describing}, EuroSAT~\citep{helber2019eurosat}, and UCF101~\citep{soomro2012ucf101}. The original test pools are modified along three axes. Open-set pools are scored on the known images, with a rejected known image counted as an error. The orange line shows the state-of-the-art method SOTA (Self-
adaptive Optimal Transport;~\citet{hu2026sota}). The grey line and band show the mean and the minimum to maximum range across eight CLIP-only TTA methods: TransCLIP~\citep{zanella2024boosting}, SOTA with CLIP features, ADAPT~\citep{zhang2025backpropagation}, CLIP prototypes, ZLaP~\citep{stojnic2024label}, GDA~\citep{wang2024hard}, StatA~\citep{zanella2025realistic}, and LAME~\citep{boudiaf2022parameter}.}}
\vspace{-16pt}
\label{fig:motivation}
\vspace{-6pt}
\end{figure}

\paragraph{Sensitivity to the prior.}
Methods that aggregate evidence across test images can depend on how that evidence is distributed. A prescribed class marginal can conflict with the pool's class frequencies or allocate mass to absent classes. Caches built from VLM-generated pseudo-labels, as in TDA~\citep{karmanov2024efficient}, DMN~\citep{zhang2024dual}, and COSMIC~\citep{huang2025cosmic}, can retain confident errors on unknown images despite confidence filtering, allowing those errors to influence subsequent predictions. Figure~\ref{fig:motivation} examines performance across these prior settings. SOTA~\citep{hu2026sota}, the strongest evaluated baseline on the original pools, gains $6.8$ points there against $7.7$ for \ourmethodshort{} and keeps a positive mean gain only at the mildest level of each axis, $4.5$ at $\rho=10$, $2.5$ with a quarter of the classes absent, and $2.4$ with a quarter of the pool unknown. It is already below zero-shot at $\rho=100$ and with half of the pool unknown, and at the strongest level of the two class axes it loses $4.6$ and $3.2$ points.
\ourmethodshort{} retains non-negative mean gains throughout the evaluated settings. Access to complementary visual features alone therefore does not ensure robustness to unknown priors.
\vspace{-8pt}

\paragraph{Toward robustness to unknown priors.}
These observations motivate combining pool-derived predictions with an anchor derived from the zero-shot predictions and held fixed during refinement. Geometric evidence should guide the relative weighting of complementary feature views. This refinement should neither impose uniform class frequencies nor require every candidate class to be present. Potentially unknown images should also be screened before contributing to refinement. Comparisons with additional class names can provide evidence that a cluster is better explained outside $\mathcal{Y}$. We develop a method around these principles and evaluate whether one fixed configuration can preserve gains on the original pools while avoiding negative mean gains across the tested prior settings.

%% file: sec/04_method.tex
\section{Method}
\label{sec:method}
\label{sec:rw_method}
\vspace{-4pt}

\begin{figure}[t]
\centering
\vspace{-8pt}
\includegraphics[width=\linewidth,height=6.2cm,keepaspectratio]{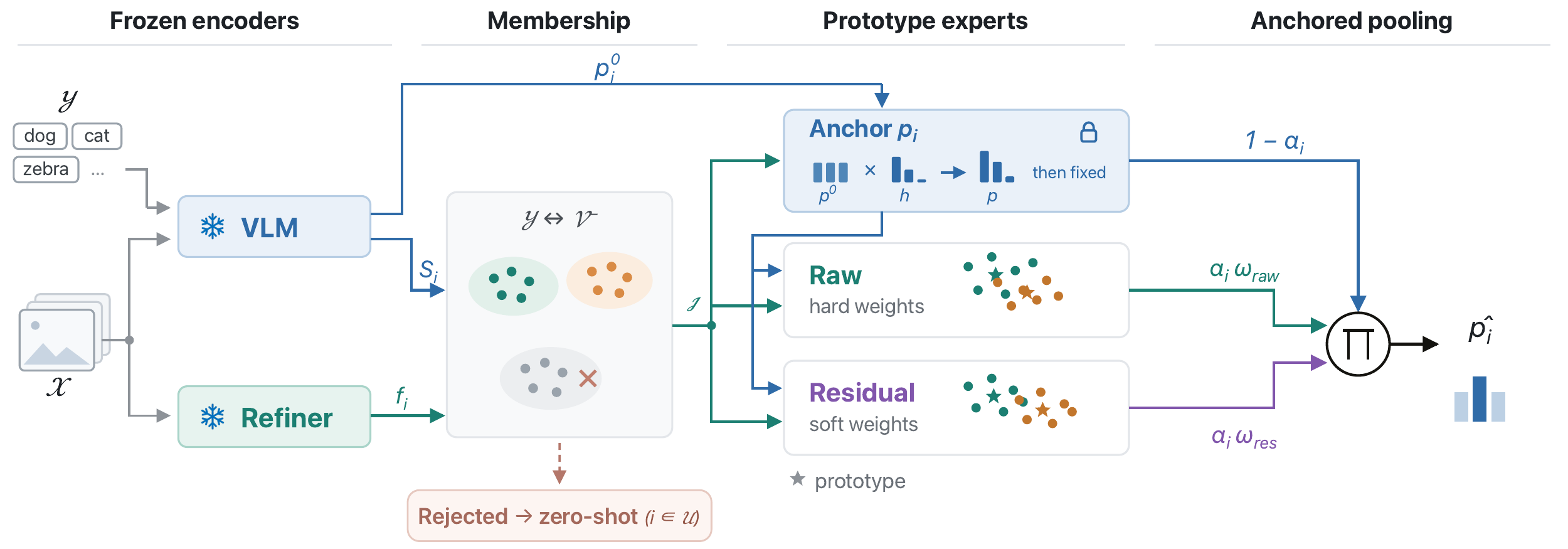}
\vspace{-16pt}
\caption{\footnotesize  {Our proposed method \textbf{\ourmethodshort{}}~(\ourmethodlong{}): Membership screening determines the retained pool. Its predicted-label histogram adjusts $p_i^0$ into an anchor $p_i$ that is held fixed during refinement. Raw and residual prototype experts are pooled with this anchor. Confidence sets their total coefficient and geometry their relative weights. Rejected images $i\in\mathcal{U}$ retain $p_i^0$.}}
\vspace{-12pt}
\label{fig:rw_pipeline}
\end{figure}

We introduce \ourmethodshort{}, a transductive refinement for pools with unknown priors that screens potentially unknown images and pools prototype predictions from a self-supervised encoder with a zero-shot anchor held fixed during refinement. Figure~\ref{fig:rw_pipeline} illustrates this pipeline, from membership screening and anchor formation to prototype experts and anchored pooling, and Sections~\ref{sec:rw_membership}--\ref{sec:rw_prototypes} describe these stages in turn.
\vspace{-4pt}

Given candidate labels $\mathcal Y=\{y_1,\ldots,y_C\}$ and an unlabeled pool $\mathcal X=\{x_1,\ldots,x_N\}$ with an unknown prior, \ourmethodshort{} combines two frozen models, a base and a refiner. The \textbf{base} VLM supplies a zero-shot distribution $p_i^0\in\Delta_C$ over the $C$ classes, a unit image embedding $u_i$, and unit text embeddings $t_c$. The \textbf{refiner}, a self-supervised encoder (DINOv2 in our experiments), supplies a unit visual embedding $f_i\in\mathbb S^{d-1}$. The transductive procedure returns a distribution $\widehat p_i$ for every image and the unknown set $\mathcal U$ of images it rejects, uses one configuration across the evaluated datasets and prior settings, and receives neither target labels nor information about the prior. Constants are written as symbols, with values in Appendix~\ref{app:rw_spec}.

\ourmethodshort{} makes three decisions before producing its final predictions.

\noindent\textbf{1. Screen the pool.}
Membership screening combines a cluster-mean score with an individual veto. Flagged images are reported as unknown and excluded from subsequent statistics, and the retained images form the refinement pool (Section~\ref{sec:rw_membership}). Screening reduces contamination but can miss unknown images.

\noindent\textbf{2. Construct the fixed anchor.}
When the retained pool's predictions are concentrated, its predicted-label histogram adjusts the zero-shot posterior once. The resulting anchor is held fixed throughout prototype refinement, preserving the same semantic reference as assignments change (Section~\ref{sec:rw_anchor}).

\noindent\textbf{3. Combine prototype evidence.}
The raw view preserves the refiner features, and the residual view removes the leading within-pseudo-class variation. Since this projection can also remove class information, both views are retained. Anchor confidence sets the total prototype exponent, while geometric scores allocate it between the views (Sections~\ref{sec:rw_geometry} and~\ref{sec:rw_prototypes}).

\subsection{Screening membership before aggregation}
\label{sec:rw_membership}
\vspace{-4pt}

Images outside the label set contaminate pooled prototypes, so membership is decided first, and the decision must preserve difficult known images as well as identify unknowns. A threshold obtained by splitting observed scores into two groups can reject lower-scoring known images even when no unknown class is present.
Geometric coherence alone also cannot establish membership in $\mathcal Y$, since unknown images can form coherent clusters and contaminate prototypes. We therefore compare candidate names with an external vocabulary and aggregate this membership evidence within visual clusters, with an individual veto for strongly supported images. A fixed vocabulary of nouns and adjectives is scored against the candidate text embeddings by the 95th percentile of the cosine similarities, and the lowest-scoring fraction is kept as \emph{negatives}, words the candidate names do not describe (the mining step of NegLabel~\citep{jiang2024negative}). Mining uses the class names but no test images and yields $M$ negatives with unit embeddings $n_1,\ldots,n_M$, which a seeded random shuffle partitions into $G$ groups $\mathcal N_1,\ldots,\mathcal N_G$ of $m=M/G$ words each. The grouping carries no semantic structure, and averaging over groups keeps a few negatives that happen to resemble an image from dominating a single ratio. From these negatives we build a membership score that is meant to be cut at a fixed value, not ranked, so it is formed from means rather than sums and lies on a common scale for every dataset. The second source is the geometry of the refiner space, in which unknown images tend to form clusters of their own. The rejection of Eq.~(\ref{eq:rw_reject}) is therefore decided per cluster, with an individual veto for images the text evidence clearly retains, so that known images are not discarded one by one. For image $i$, let $A_i$ be its mean similarity mass over the candidate names and $B_{ig}$ its mean similarity mass over the negatives of group $g$, both at logit scale $s$. The membership score is the share the candidate names retain, averaged over groups,
\vspace{-6pt}
\begin{equation}
 A_i=\frac1C\sum_c e^{s u_i^\top t_c},
 \qquad
 B_{ig}=\frac1m\sum_{j\in\mathcal N_g}e^{s u_i^\top n_j},
 \qquad
 S_i=\frac1G\sum_{g=1}^G\frac{A_i}{A_i+B_{ig}}.
 \label{eq:rw_score}
\end{equation}
An image the label set explains well has $A_i\gg B_{ig}$ and $S_i$ near one. $S_i$ is a relative membership score rather than a calibrated probability.
\vspace{-4pt}

An ambiguous individual score need not indicate an unknown image. We therefore require both cluster-level evidence and an individual veto before excluding an image from refinement. Cosine $k$-means partitions $\{f_i\}$ into $K$ clusters, and with $\mathcal A(i)$ the cluster containing $i$,
\vspace{-4pt}
\begin{equation}
 \overline S_{\mathcal A}=\frac1{|\mathcal A|}\sum_{i\in\mathcal A}S_i,
 \qquad
 \mathcal U=\bigl\{\,i:\ \overline S_{\mathcal A(i)}<\tfrac12
     \ \text{and}\ S_i<\gamma\,\bigr\}.
 \label{eq:rw_reject}
\end{equation}
A cluster is rejected when its mean normalized membership evidence falls below one half (Appendix~\ref{app:rw_design}), and the fixed veto $\gamma$ retains images with strong individual evidence even in low-scoring clusters. Images in the unknown set $\mathcal U$ keep $\widehat p_i=p_i^0$, and all subsequent statistics use the retained set $\mathcal I=\{1,\ldots,N\}\setminus\mathcal U$ of size $n$.
\vspace{-6pt}

\subsection{Accounting for uneven predicted class support}
\label{sec:rw_anchor}
\vspace{-4pt}
Screening addresses membership, but the retained pool can still support the classes unevenly. A class that receives many pseudo-labels yields a prototype averaged over many images, whereas a class that receives a handful yields one that a few erroneous assignments can dominate. We therefore let the predicted class frequencies adjust the anchor once, and only when predictions are concentrated. Let $h\in\Delta_C$ be the histogram of predicted labels over the retained pool, whose entry $h_c$ is the fraction of retained images whose zero-shot prediction is class $c$, so that $h$ sums to one and a class that receives no prediction has $h_c=0$. Let $\widetilde h$ be its smoothed version with a fixed constant $\delta_h>0$, which keeps every entry positive, and $\nu_0$ the entropy-effective fraction of classes that receive predictions,
\begin{equation}
 h_c=\frac1n\sum_{i\in\mathcal I}\mathbf1\{\arg\max_jp^0_{ij}=c\},
 \qquad
 \widetilde h_c=\frac{h_c+\delta_h/C}{1+\delta_h},
 \qquad
 \nu_0=\frac{\exp H(h)}C,
 \label{eq:rw_hist}
\end{equation}
where $H$ is the entropy of $h$ before smoothing, so that $\nu_0=1$ on a uniform histogram and $\nu_0$ approaches $1/C$ when one class takes every prediction. Concentrated predictions, $\nu_0<\tfrac12$, trigger the adjustment
\vspace{-4pt}
\begin{equation}
 p_{ic}\propto p^0_{ic}\,\widetilde h_c^{\,\eta},
 \qquad
 \eta=\tfrac12\,\mathbf1\{\nu_0<\tfrac12\},
 \label{eq:rw_anchor}
\end{equation}
normalized over classes, which favors classes with greater predicted support. The exponent $\eta$ sets its strength. Applying the histogram directly, $\eta=1$, can feed back the errors of $p^0$ from which $h$ is estimated, so we use its square root, and $\eta=0$ leaves $p_i=p_i^0$ on a pool whose predictions are spread. The adjustment is not an estimate of the true known-class prior. Eq.~(\ref{eq:rw_anchor}) has the algebraic form of a label-shift correction under a uniform reference prior, with the smoothed predicted histogram in place of a target-prior estimate and $\eta$ damping it, and $\eta=0$ returns the zero-shot posterior. Once formed, $p_i$ is held fixed throughout refinement.
\vspace{-4pt}

\subsection{Assessing separation in complementary feature views}
\label{sec:rw_geometry}
\vspace{-4pt}

A prototype is only as good as the separation of the images that form it. In the refiner space, a few directions of variation that have nothing to do with class, such as lighting, background, or viewpoint, can spread the images of one pseudo-class apart and dominate that separation. We therefore build a second view of the pool with those directions removed. To find them, we look at the scatter inside the pseudo-classes rather than the scatter of the whole pool, because the leading directions of the whole pool also carry the differences between pseudo-class means that we want to keep. Let $\widehat y_i=\arg\max_c p_{ic}$ be the anchor's pseudo-label, $n_c$ the number of retained images with $\widehat y_i=c$, $m_c=\tfrac{1}{n_c}\sum_{i\in\mathcal I:\widehat y_i=c}f_i$ the mean refiner embedding of those images, and $\overline f=\tfrac1n\sum_{i\in\mathcal I}f_i$ the mean of the retained pool. The within-pseudo-class scatter collects how far each image sits from its own class mean, and the projection $P$ removes its $k$ leading directions, a fixed number,
\begin{equation}
 S_W=\sum_{i\in\mathcal I}(f_i-m_{\widehat y_i})(f_i-m_{\widehat y_i})^\top,
 \qquad
 P=I-V_kV_k^\top,
 \qquad
 f_i^{\rm res}=\operatorname{unit}\!\left(P(f_i-\overline f)\right),
 \label{eq:rw_views}
\end{equation}
where $V_k$ holds the $k$ leading orthonormal eigenvectors of $S_W$ and $\operatorname{unit}(a)=a/\|a\|$ for nonzero $a$. The projection removes the rank-$k$ subspace that carries the most within-pseudo-class variance. The projection has no way of knowing whether a direction it removes also separates the classes, so we keep the untouched view $f_i^{\rm raw}=f_i$ beside the residual view and never choose between the two. Instead we measure what the projection cost. The between-pseudo-class scatter $S_B$ collects how far the class means sit from the pool mean, and $\phi$ is the fraction of it that survives the projection,
\begin{equation}
 \phi=\frac{\operatorname{tr}(PS_BP)}{\operatorname{tr}(S_B)}\in[0,1],
 \qquad
 S_B=\sum_{c:n_c>0}n_c(m_c-\overline f)(m_c-\overline f)^\top.
 \label{eq:rw_retention}
\end{equation}
Since $\operatorname{tr}(PS_BP)=\operatorname{tr}(S_B)-\sum_{j\le k}v_j^\top S_Bv_j$, the projection lowers $\phi$ exactly when the class means differ along the directions it removed. A value near one means the class means were left intact, and a small value means the projection removed part of the class signal together with the nuisance, in which case the residual view is discounted by $\phi$ in Section~\ref{sec:rw_combine}.
\vspace{-4pt}

The two views need not separate the pseudo-classes equally well, and a view that does not separate them should not be trusted with a prototype. We measure separation by asking, for each image, how much closer it sits to the center of its own pseudo-class than to the nearest other one. In view $v$, let $\bar c_c^v$ be the normalized mean of the images assigned to class $c$, and let $a_i^v$ and $b_i^v$ be the cosine of image $i$ to its own center and to the closest competing centre. The normalized centroid cosine margin (NCCM) averages their normalized difference,
\begin{equation}
 M_v=\frac1n\sum_{i\in\mathcal I}
       \frac{a_i^v-b_i^v}{\max(|a_i^v|,|b_i^v|,10^{-8})},
 \qquad
 a_i^v=(f_i^v)^\top\bar c_{\widehat y_i}^v,
 \qquad
 b_i^v=\max_{c\ne\widehat y_i}(f_i^v)^\top\bar c_c^v.
 \label{eq:rw_margin}
\end{equation}
It is computed once from the anchor's partition, before any prototype is built. A positive $M_v$ says that images sit closer to their own center on average, not that every image does or that the pseudo-labels are correct. It is used only to weight the two views in Section~\ref{sec:rw_combine}.
\vspace{-4pt}

\subsection{Retaining the anchor during prototype refinement}
\vspace{-4pt}
\label{sec:rw_prototypes}
\label{sec:rw_combine}

Even after screening and geometric processing, some images remain assigned to the wrong class, so prototype predictions are combined with the anchor rather than used on their own. In each view, the anchor assigns images to classes, the prototype of a class is the direction of the weighted sum of its images, and an image is scored by its cosine to each prototype,
\begin{equation} \mu_c^v=\operatorname{unit}\Bigl(\textstyle\sum_{i\in\mathcal I}w_{ic}^v f_i^v\Bigr),
 \qquad
 r_{ic}^v=\operatorname{softmax}_c\!\left((f_i^v)^\top\mu_c^v/\tau\right),
 \label{eq:rw_proto}
\end{equation}
with a fixed temperature $\tau$ and nonnegative weights $w_{ic}^v$ derived from the anchor. The residual view builds its prototypes once from $p_i$, while the raw view, which retains more noise, reassigns confident images to their current best class for one to three rounds (Appendix~\ref{app:rw_design}). A class that receives no weight keeps a zero prototype and a zero logit, which is not a masked class.
\vspace{-4pt}

This prediction never replaces the anchor. It is pooled with it in log space at an exponent that grows as the anchor becomes less confident,
\begin{equation} q_i^v=\operatorname{normalize}\!\left(p_i^{1-\alpha_i}(r_i^v)^{\alpha_i}\right),
 \qquad
 \alpha_i=\tfrac14+\tfrac12\left(1-\max_c p_{ic}\right),
 \label{eq:rw_pool}
\end{equation}
so higher anchor confidence gives the prototype prediction a smaller exponent, and $\alpha_i\in[\tfrac14,\tfrac34]$ keeps both sources active. For positive $p_i$ and $r_i^v$ this is the unique minimizer of $\mathrm{KL}(q\|r_i^v)+\lambda_i\mathrm{KL}(q\|p_i)$ with $\lambda_i=(1-\alpha_i)/\alpha_i$ (Proposition~\ref{prop:rw_kl}).
\vspace{-4pt}

Finally each view is credited for the structure its margin showed. With $e_{\rm raw}=[M_{\rm raw}]_+^2$ and $e_{\rm res}=(\phi[M_{\rm res}]_+)^2$, where a non-positive margin gives zero and $\phi$ discounts the residual view for the structure its projection removed, the two predictions are combined in proportion to these strengths,
\begin{equation}
 \widehat p_i\propto\prod_v(q_i^v)^{\omega_v}
 \propto p_i^{1-\alpha_i}\prod_v(r_i^v)^{\alpha_i\omega_v},
 \qquad
 \omega_v=\frac{e_v}{e_{\rm raw}+e_{\rm res}}.
 \label{eq:rw_bary}
\vspace{-4pt}
\end{equation}
Because the weights sum to one, the anchor keeps the exponent $1-\alpha_i$ whatever the geometry says. In this pooling rule, confidence therefore sets the total prototype exponent, while geometry determines its allocation across views. When both strengths are zero, neither view has shown structure, and a whitened third view is consulted if the pseudo-labels cover enough of the label set, otherwise the output is the anchor $p_i$ (Appendix~\ref{app:rw_spec}).

%% file: sec/05_experiment.tex
\section{Experiments}
\label{sec:experiments}
\vspace{-4pt}

\begin{table}
[tb]\centering\scriptsize\setlength{\tabcolsep}{4pt}
\vspace{-8pt}
\caption{\footnotesize{\textbf{Class imbalance.} Accuracy (\%) on ImageNet (IN), the ten cross-domain datasets, and their mean, for CLIP ViT-B/16 with DINOv2-L.}}
\label{tab:imbalance}
\begin{tabular}{l l r r r r r r r r r r r r c}\toprule
pool & method & IN & Cal & Pets & Cars & Flow & Food & Airc & SUN & DTD & Euro & UCF & mean & CD mean \\ \midrule
\multirow{7}{*}{original} & zero-shot & 70.2 & 95.0 & 90.8 & 68.2 & 73.4 & 87.3 & 30.4 & 64.3 & 54.6 & 52.2 & 71.9 & 68.9 & 68.8 \\
 & TransCLIP & 72.7 & 94.2 & 92.4 & 70.4 & 80.9 & 88.2 & 31.1 & 69.8 & 56.6 & 58.3 & 76.3 & 71.9 & 71.8 \\
 & GDA & 70.8 & 95.4 & 92.6 & 71.0 & 78.1 & 86.5 & 31.8 & 69.2 & 57.2 & 59.1 & 74.7 & 71.5 & 71.6 \\
 & StatA & 72.5 & 95.3 & 92.2 & 68.8 & 77.9 & 88.1 & 29.0 & 69.5 & 56.3 & 57.9 & 76.5 & 71.3 & 71.2 \\
 & COSMIC & 72.3 & 94.1 & 93.4 & 69.1 & 79.9 & 85.0 & 30.5 & 67.4 & 56.5 & 58.3 & 74.8 & 71.0 & 70.9 \\
 & SOTA & 78.0 & 96.3 & \textbf{94.8} & 73.5 & 83.6 & 89.0 & 27.8 & 72.1 & 52.7 & \textbf{85.0} & \textbf{80.1} & 75.7 & 75.5 \\
 & \ourmethodshort{}~(Ours) & \textbf{80.4} & \textbf{97.8} & 94.7 & \textbf{76.0} & \textbf{84.8} & \textbf{89.8} & \textbf{39.4} & \textbf{72.5} & \textbf{63.2} & 65.1 & 79.6 & \textbf{76.7} & \textbf{76.3} \\
\midrule
\multirow{7}{*}{$\rho=10$} & zero-shot & 70.3 & 95.0 & 91.7 & 69.7 & 73.6 & 87.3 & 30.4 & 64.3 & 54.5 & 54.4 & 72.3 & 69.4 & 69.3 \\
 & TransCLIP & 71.9 & 94.2 & 92.6 & 70.2 & 80.8 & 87.9 & 30.5 & 68.4 & 56.1 & 53.9 & 75.2 & 71.1 & 71.0 \\
 & GDA & 70.7 & 95.4 & 92.6 & 71.9 & 78.3 & 86.7 & 31.2 & 67.7 & 55.1 & 60.8 & 74.0 & 71.3 & 71.4 \\
 & StatA & 71.8 & 95.3 & 92.0 & 69.7 & 78.0 & 87.8 & 28.9 & 68.1 & 56.6 & 56.8 & 74.7 & 70.9 & 70.8 \\
 & COSMIC & 70.5 & 94.2 & 92.5 & 69.9 & 80.4 & 84.7 & 30.4 & 65.2 & 53.7 & 54.0 & 73.1 & 69.9 & 69.8 \\
 & SOTA & 76.2 & 96.3 & 93.4 & 74.7 & 84.3 & 88.0 & 28.2 & 69.7 & 49.6 & \textbf{73.4} & \textbf{79.0} & 73.9 & 73.7 \\
 & \ourmethodshort{}~(Ours) & \textbf{79.4} & \textbf{97.8} & \textbf{94.3} & \textbf{76.8} & \textbf{84.9} & \textbf{89.7} & \textbf{37.1} & \textbf{71.3} & \textbf{61.1} & 65.1 & 78.9 & \textbf{76.0} & \textbf{75.7} \\
\midrule
\multirow{7}{*}{$\rho=100$} & zero-shot & 70.1 & 95.3 & 92.4 & 70.8 & 72.3 & 87.4 & 30.8 & 64.3 & 54.6 & 58.1 & 73.0 & 69.9 & 69.9 \\
 & TransCLIP & 70.0 & 94.3 & 92.1 & 69.0 & 75.7 & 87.5 & 29.9 & 66.6 & 53.4 & 46.7 & 75.4 & 69.2 & 69.1 \\
 & GDA & 70.2 & 95.6 & 92.7 & 72.0 & 75.5 & 86.9 & 31.3 & 66.5 & 54.7 & \textbf{63.4} & 73.9 & 71.1 & 71.2 \\
 & StatA & 71.1 & 95.7 & 93.0 & 72.0 & 76.2 & 87.4 & 30.2 & 67.1 & 55.9 & 51.1 & 76.6 & 70.6 & 70.5 \\
 & COSMIC & 69.6 & 94.2 & 92.7 & 70.8 & 77.8 & 83.2 & 30.7 & 64.8 & 54.3 & 46.1 & 73.2 & 68.9 & 68.8 \\
 & SOTA & 71.0 & 93.8 & 90.6 & 69.9 & 79.9 & 84.8 & 27.0 & 65.1 & 45.4 & 56.4 & 74.7 & 69.0 & 68.8 \\
 & \ourmethodshort{}~(Ours) & \textbf{77.1} & \textbf{97.8} & \textbf{93.8} & \textbf{75.7} & \textbf{82.6} & \textbf{89.2} & \textbf{35.1} & \textbf{69.3} & \textbf{58.3} & 59.5 & \textbf{77.7} & \textbf{74.2} & \textbf{73.9} \\
\midrule
\multirow{7}{*}{$\rho=1000$} & zero-shot & 70.5 & 95.8 & 92.0 & 70.6 & 71.0 & 87.1 & 30.4 & 64.2 & 54.6 & 56.1 & 73.8 & 69.6 & 69.6 \\
 & TransCLIP & 69.4 & 93.0 & 91.0 & 68.1 & 73.2 & 86.4 & 29.7 & 65.0 & 52.8 & 38.7 & 73.5 & 67.4 & 67.1 \\
 & GDA & 70.5 & 95.8 & 92.2 & 71.5 & 73.3 & 86.7 & 30.8 & 65.7 & 54.7 & \textbf{59.4} & 74.4 & 70.4 & 70.5 \\
 & StatA & 71.5 & 96.3 & 93.5 & 72.3 & 75.1 & 86.7 & 29.9 & 66.7 & 55.8 & 43.8 & \textbf{77.4} & 69.9 & 69.8 \\
 & COSMIC & 70.5 & 94.0 & 91.9 & 70.5 & 76.1 & 82.6 & 31.8 & 63.7 & 55.0 & 39.0 & 73.8 & 68.1 & 67.8 \\
 & SOTA & 68.6 & 87.4 & 87.4 & 66.2 & 74.6 & 81.5 & 25.9 & 62.2 & 43.1 & 45.5 & 72.5 & 65.0 & 64.6 \\
 & \ourmethodshort{}~(Ours) & \textbf{76.1} & \textbf{97.9} & \textbf{94.6} & \textbf{74.2} & \textbf{79.1} & \textbf{90.0} & \textbf{34.7} & \textbf{68.2} & \textbf{56.7} & 56.2 & 77.1 & \textbf{73.2} & \textbf{72.9} \\
\bottomrule
\end{tabular}
\vspace{-12pt}
\end{table}

\paragraph{Setup.}
We use ImageNet~\citep{deng2009imagenet} and ten cross-domain datasets: Caltech101~\citep{fei2004learning}, Oxford Pets~\citep{parkhi2012cats}, Stanford Cars~\citep{krause20133d}, Flowers102~\citep{nilsback2008automated}, Food101~\citep{bossard2014food}, FGVC Aircraft~\citep{maji2013fine}, SUN397~\citep{xiao2010sun}, DTD~\citep{cimpoi2014describing}, EuroSAT~\citep{helber2019eurosat}, and UCF101~\citep{soomro2012ucf101}. Pools are drawn without replacement from the test splits of \citet{zhou2022learning}, and the original pool is the full test split.
% We use ImageNet and ten cross-domain datasets (Caltech101, Oxford Pets, Stanford Cars, Flowers102, Food101, FGVC Aircraft, SUN397, DTD, EuroSAT, UCF101), with pools drawn from each test set without replacement. 
% The original pool is the test set as released. 
Long-tailed pools decay the class counts exponentially to $1/\rho$ of the head, $\rho\in\{10,100,1000\}$, absent-class pools remove a random quarter or half of the classes from the pool while the full label set is retained, and open-set pools add Places images as unknowns until they form $25$, $50$, or $75\,\%$ of the pool. Class-axis results average four seeds, with ten altered-pool draws per cross-domain dataset and three on ImageNet. The main open-set comparison in Table~\ref{tab:openset} instead retains each full known test split and draws the required unknown images without replacement from a 166,500-image Places365 bank. Open-set ablations keep their capped, repeated-draw protocol, as their captions state. The base model is CLIP ViT-B/16 and the refiner DINOv2 ViT-L/14. The zero-shot posterior averages sixteen views of each image over the dataset prompt templates. On open-set pools accuracy is measured on the known images, with a rejected known image counted as an error, and Appendix~\ref{app:robustness} scores all images with the unknown images as one extra class.

\vspace{-8pt}
\paragraph{Class imbalance.}
On the original pool \ourmethodshort{} gains $7.7$ points and SOTA $6.8$ (Table~\ref{tab:imbalance}). As $\rho$ grows, SOTA falls to $4.5$, $-1.0$, and $-4.7$ relative to zero-shot, below it on ten datasets at $\rho=1000$, while \ourmethodshort{} keeps $6.6$, $4.3$, and $3.5$ and stays above zero-shot on every dataset. The gap in mean accuracy at $\rho=1000$ is $8.2$ points. COSMIC never moves more than $2.2$ points from zero-shot, and among the CLIP-only methods of Table~\ref{tab:imbalance}, GDA is the most stable, $2.5$ to $0.8$. On EuroSAT, where the balanced assumption holds, SOTA's transport gains $33$ points against $13$ for the anchored \ourmethodshort{} and then loses $11$ at $\rho=1000$.

\begin{table}[tb]\centering\scriptsize\setlength{\tabcolsep}{4pt}
\vspace{-8pt}
\caption{\footnotesize {\textbf{Absent classes.} Accuracy (\%) when a random quarter or half of the label set is removed from the original pool. CD mean excludes ImageNet.}}
\vspace{-8pt}
\label{tab:absent}
\begin{tabular}{l l r r r r r r r r r r r r  c}\toprule
pool & method & IN & Cal & Pets & Cars & Flow & Food & Airc & SUN & DTD & Euro & UCF & Mean & CD mean \\ \midrule
\multirow{7}{*}{25\,\% absent} & zero-shot & 70.4 & 95.0 & 91.0 & 68.0 & 73.6 & 87.3 & 30.7 & 64.4 & 54.4 & 53.9 & 72.0 & 69.1 & 69.0 \\
 & TransCLIP & 72.1 & 91.8 & 91.8 & 68.8 & 78.9 & 87.6 & 31.3 & 68.7 & 55.9 & 58.1 & 74.9 & 70.9 & 70.8 \\
 & GDA & 70.8 & 95.3 & 92.4 & 70.5 & 77.4 & 86.0 & 32.0 & 68.8 & 56.1 & 60.9 & 74.2 & 71.3 & 71.4 \\
 & StatA & 72.3 & 95.1 & 92.3 & 69.7 & 78.4 & 87.5 & 29.6 & 69.0 & 55.9 & 59.0 & 75.8 & 71.3 & 71.2 \\
 & COSMIC & 71.1 & 94.5 & 92.2 & 68.5 & 79.4 & 83.2 & 31.5 & 66.5 & 54.5 & 57.8 & 73.3 & 70.2 & 70.1 \\
 & SOTA & 75.1 & 87.3 & 91.1 & 70.7 & 78.8 & 86.2 & 27.5 & 68.9 & 50.3 & \textbf{76.7} & 75.4 & 71.6 & 71.3 \\
 & \ourmethodshort{}~(Ours) & \textbf{79.6} & \textbf{97.4} & \textbf{93.8} & \textbf{74.6} & \textbf{83.1} & \textbf{89.3} & \textbf{38.9} & \textbf{71.6} & \textbf{61.4} & 65.5 & \textbf{78.8} & \textbf{75.8} & \textbf{75.4} \\
\midrule
\multirow{7}{*}{50\,\% absent} & zero-shot & 69.8 & 94.8 & 90.8 & 68.3 & 72.8 & 87.3 & 30.5 & 64.2 & 55.5 & 51.2 & 72.0 & 68.8 & 68.7 \\
 & TransCLIP & 70.3 & 89.1 & 90.4 & 66.2 & 74.7 & 86.9 & 30.9 & 66.7 & 55.2 & 49.7 & 70.5 & 68.2 & 68.0 \\
 & GDA & 70.1 & 94.9 & 91.7 & 70.3 & 75.6 & 85.7 & 31.8 & 67.8 & 56.5 & 55.6 & 72.7 & 70.2 & 70.3 \\
 & StatA & 71.7 & 95.3 & 92.3 & 71.4 & 78.0 & 86.9 & 30.1 & 67.9 & 56.9 & 50.8 & 74.5 & 70.5 & 70.4 \\
 & COSMIC & 69.7 & 94.0 & 92.1 & 67.9 & 76.8 & 82.6 & 31.1 & 65.1 & 56.7 & 43.5 & 73.0 & 68.4 & 68.3 \\
 & SOTA & 69.8 & 79.9 & 85.2 & 65.0 & 72.7 & 81.9 & 25.7 & 63.9 & 47.1 & \textbf{62.1} & 68.6 & 65.6 & 65.2 \\
 & \ourmethodshort{}~(Ours) & \textbf{77.4} & \textbf{96.9} & \textbf{92.5} & \textbf{73.3} & \textbf{80.3} & \textbf{88.5} & \textbf{37.2} & \textbf{69.8} & \textbf{60.6} & 54.9 & \textbf{76.1} & \textbf{73.4} & \textbf{73.0} \\
\bottomrule
\end{tabular}
\vspace{-2pt}
\end{table}

\vspace{-8pt}
\paragraph{Absent classes.}
A label set is usually fixed for a whole taxonomy, while a single deployment often observes only part of it. SOTA's balancing term must assign the absent classes, so its gain shrinks to $2.5$ with a quarter absent and becomes a loss of $3.2$ with half absent, below zero-shot on most datasets (Table~\ref{tab:absent}). COSMIC and TransCLIP also fall below zero-shot at that level while GDA and StatA keep $1.4$ and $1.7$. \ourmethodshort{} gains $6.6$ and $4.6$ points on average and stays above zero-shot on every dataset.

\begin{table}[tb]\centering\scriptsize\setlength{\tabcolsep}{3pt}
\caption{\footnotesize {\textbf{Open-set.} Accuracy (\%) on the known images when Places images form 25, 50, or 75\,\% of the pool. A rejected known image counts as an error. H-score is the harmonic mean of the mean known accuracy and the mean unknown recall of each dataset, averaged over the eleven datasets. Methods without a rejection step have zero recall and thus an H-score of $0.0$.}}
\vspace{-8pt}
\label{tab:openset}
\begin{tabular}{l l r r r r r r r r r r r r c c}\toprule
pool & method & IN & Cal & Pets & Cars & Flow & Food & Airc & SUN & DTD & Euro & UCF & Mean & CD mean & H-score \\ \midrule
\multirow{8}{*}{25\,\% unknown} & zero-shot & 70.2 & 94.8 & 90.7 & 68.2 & 73.1 & 87.4 & 30.5 & 64.3 & 54.7 & 52.2 & 71.8 & 68.9 & 68.8 & 0.0 \\
 & ROSITA & 50.8 & 61.7 & 88.2 & 65.2 & 67.5 & 82.6 & 23.4 & 44.7 & 36.6 & 41.0 & 50.0 & 55.6 & 56.1 & \textbf{68.1} \\
 & UniEnt & 48.6 & 63.2 & 87.9 & 65.4 & 67.3 & 84.7 & 23.7 & 42.7 & 36.6 & 37.9 & 49.9 & 55.2 & 55.9 & 67.4 \\
 & ZS-NTTA & 61.7 & 88.7 & 86.0 & 62.6 & 62.4 & 84.9 & 5.6 & 59.3 & 27.2 & 27.6 & 60.4 & 56.9 & 56.5 & 54.1 \\
 & DDE & 59.2 & 54.6 & 87.6 & 65.8 & 67.0 & 85.4 & 23.5 & 53.5 & 9.8 & 2.6 & 59.9 & 51.7 & 51.0 & 60.1 \\
 & OpenXpert & 53.3 & 60.2 & 66.4 & 61.1 & 50.8 & 57.3 & 18.3 & 43.4 & 29.4 & 29.5 & 50.1 & 47.3 & 46.6 & 60.4 \\
 & NISP & 64.6 & 83.5 & 85.4 & 62.7 & 63.1 & 84.1 & 12.2 & 61.9 & 29.0 & 24.4 & 62.1 & 57.5 & 56.8 & 60.2 \\
 & \ourmethodshort{} (Ours) & \textbf{80.1} & \textbf{97.6} & \textbf{94.5} & \textbf{75.9} & \textbf{84.8} & \textbf{89.8} & \textbf{39.6} & \textbf{72.1} & \textbf{63.2} & \textbf{58.4} & \textbf{78.8} & \textbf{75.9} & \textbf{75.5} & 56.6 \\
\midrule
\multirow{8}{*}{50\,\% unknown} & zero-shot & 70.2 & 94.8 & 90.7 & 68.2 & 73.1 & 87.4 & 30.5 & 64.3 & 54.7 & 52.2 & 71.8 & 68.9 & 68.8 & 0.0 \\
 & ROSITA & 55.0 & 66.6 & 88.1 & 65.4 & 67.3 & 82.5 & 23.6 & 50.9 & 38.3 & 42.4 & 50.5 & 57.3 & 57.6 & \textbf{69.1} \\
 & UniEnt & 54.2 & 67.5 & 88.1 & 65.4 & 67.4 & 84.8 & 23.7 & 46.9 & 38.9 & 38.7 & 50.5 & 56.9 & 57.2 & 68.2 \\
 & ZS-NTTA & 62.0 & 86.9 & 87.1 & 64.2 & 64.0 & 84.9 & 5.9 & 58.8 & 26.7 & 26.0 & 59.5 & 56.9 & 56.4 & 60.5 \\
 & DDE & 60.1 & 62.4 & 86.7 & 65.9 & 66.6 & 85.1 & 23.7 & 54.3 & 14.0 & 2.2 & 60.9 & 52.9 & 52.2 & 61.2 \\
 & OpenXpert & 59.9 & 84.8 & 88.3 & 65.1 & 67.6 & 84.1 & 24.2 & 46.5 & 33.7 & 28.9 & 61.0 & 58.6 & 58.4 & 68.0 \\
 & NISP & 65.2 & 83.2 & 85.8 & 63.4 & 64.2 & 83.8 & 13.5 & 61.9 & 35.6 & 26.2 & 62.4 & 58.6 & 58.0 & 58.6 \\
 & \ourmethodshort{} (Ours) & \textbf{77.7} & \textbf{97.6} & \textbf{94.1} & \textbf{75.9} & \textbf{84.2} & \textbf{89.8} & \textbf{39.3} & \textbf{71.8} & \textbf{62.6} & \textbf{60.1} & \textbf{78.5} & \textbf{75.6} & \textbf{75.4} & 64.4 \\
\midrule
\multirow{8}{*}{75\,\% unknown} & zero-shot & 70.2 & 94.8 & 90.7 & 68.2 & 73.1 & 87.4 & 30.5 & 64.3 & 54.7 & 52.2 & 71.8 & 68.9 & 68.8 & 0.0 \\
 & ROSITA & 56.9 & 70.3 & 88.7 & 64.7 & 67.3 & 82.9 & 23.8 & 54.9 & 40.2 & 46.0 & 55.4 & 59.2 & 59.4 & 69.4 \\
 & UniEnt & 56.8 & 71.3 & 88.1 & 65.5 & 67.3 & 84.9 & 23.8 & 51.6 & 40.9 & 39.9 & 55.5 & 58.7 & 58.9 & 68.5 \\
 & ZS-NTTA & 62.3 & 85.7 & 87.8 & 64.7 & 64.8 & 84.9 & 9.7 & 58.6 & 35.1 & 21.5 & 61.0 & 57.8 & 57.4 & 63.5 \\
 & DDE & 61.2 & 65.8 & 85.9 & 65.4 & 65.4 & 84.9 & 23.0 & 55.5 & 25.0 & 2.5 & 60.9 & 54.1 & 53.4 & 62.3 \\
 & OpenXpert & 63.0 & 88.1 & 89.1 & 65.3 & 70.6 & 85.7 & 24.7 & 49.0 & 41.7 & 28.1 & 65.5 & 61.0 & 60.8 & 68.0 \\
 & NISP & 66.0 & 85.5 & 86.8 & 64.2 & 66.3 & 84.5 & 13.3 & 62.2 & 38.9 & 26.0 & 63.4 & 59.7 & 59.1 & 51.7 \\
 & \ourmethodshort{} (Ours) & 77.2 & 96.7 & 92.6 & 75.6 & 83.5 & 89.7 & 39.1 & 71.2 & 61.7 & 63.7 & 76.6 & 75.2 & 75.1 & 66.6 \\
\bottomrule\end{tabular}
\vspace{-12pt}
\end{table}

\paragraph{Open-set.}
With $25$, $50$, and $75\,\%$ unknown images, the six open-set methods obtain $47.3$ to $61.0\,\%$ mean known-image accuracy, below zero-shot at $68.9\,\%$, whereas \ourmethodshort{} obtains $75.9$, $75.6$, and $75.2\,\%$, the highest mean at every proportion and the highest known-image accuracy on every dataset (Table~\ref{tab:openset}). It rejects $0.04$, $0.39$, and $0.48\,\%$ of known images while recalling $56.1$, $65.6$, and $70.5\,\%$ of unknown images. ROSITA reaches a higher H-score, $68.1$ to $69.4$ against $56.6$ to $66.6$, by rejecting more images. On open-set pools the gain on all images comes mostly from rejection and the gain on known images from refinement (Table~\ref{tab:ablation}, the rows without the rejection step and \ourmethodshort{}). \ourmethodshort{} does not reliably reject unknown images that are semantically close to the label set.

\paragraph{Comparison with open-set TTA methods.}
Table~\ref{tab:ostta_main} compares the six open-set TTA methods on two pool types and separates two properties. On pools without unknown images they reject $21$ to $51\,\%$ of the known images and reach $37$ to $58\,\%$ known-image accuracy, against $76.7\,\%$ and no rejected image for \ourmethodshort{}. ROSITA and UniEnt split the scores they see into two groups, which also happens when every image is known, and reject $47$ and $49\,\%$ of the known images on clean pools, whereas our fixed cut on cluster-level evidence can retain the whole pool. On the $\rho=1000$ and $50\,\%$ absent pools, which contain no unknown image, these methods still reject $29$ to $52\,\%$ of the known images while \ourmethodshort{} rejects none. ROSITA, UniEnt and OpenXpert recall more unknown images and reach a higher H-score than \ourmethodshort{} on the Places pools (Table~\ref{tab:openset}), whereas with iNaturalist unknowns \ourmethodshort{} has the highest known-image accuracy and H-score, $74.8$ and $78.6$, with $0.9\,\%$ of the known images rejected.

\begin{table}[t]\scriptsize\setlength{\tabcolsep}{3pt}
\vspace{-8pt}
\begin{minipage}[t]{0.525\linewidth}\centering
\caption{\footnotesize {\textbf{Ablation.} Accuracy change over zero-shot (pp), mean over the eleven datasets.}}
\vspace{-0.2cm}
\label{tab:ablation}
\begin{tabular}{l r r r r}\toprule
variant & original & $\rho=1000$ & 50\,\% abs. & 75\,\% unk. \\ \midrule
naive DINOv2 prototype & $+4.0$ & $+0.5$ & $+1.6$ & $-5.3$ \\
w/o the rejection step & $+7.7$ & $+3.5$ & $+4.6$ & $+3.0$ \\
w/o the residual view & $+6.6$ & $+3.4$ & $+4.1$ & $+3.1$ \\
exponent fixed ($\alpha_i=1$) & $+6.8$ & $+1.8$ & $+2.8$ & $+3.5$ \\
\textbf{\ourmethodshort{}} & $\mathbf{+7.7}$ & $\mathbf{+3.5}$ & $\mathbf{+4.6}$ & $\mathbf{+4.8}$ \\
\bottomrule\end{tabular}
\end{minipage}\hfill
\begin{minipage}[t]{0.46\linewidth}\centering\setlength{\tabcolsep}{2pt}
\caption{\footnotesize {\textbf{Cost.} Time per image including image encoding, peak GPU memory and accuracy (\%) on the 50,000 ImageNet images,  one RTX 4090.}}
\vspace{-0.2cm}
\label{tab:cost_main}
\begin{tabular}{l r r r}\toprule
method & ms/image & GiB & accuracy \\ \midrule
zero-shot & 22.72 & 0.85 & 70.2 \\
GDA & 22.76 & 1.33 & 70.71 \\
StatA & 23.19 & 10.36 & 72.36 \\
TransCLIP & 23.15 & 11.24 & 72.70 \\
SOTA & 16.02 & 11.68 & 78.0 \\
\textbf{\ourmethodshort{}} & 30.12 & 4.21 & $\mathbf{80.4}$ \\
\bottomrule\end{tabular}
\end{minipage}
\vspace{-6pt}
\end{table}

\begin{table}[t]\centering\scriptsize\setlength{\tabcolsep}{4pt}\renewcommand{\arraystretch}{0.9}
\caption{\footnotesize \textbf{Open-set TTA methods on pools without unknowns and with iNaturalist unknowns.} Full known test splits of the eleven datasets. A rejected known image counts as an error, and the iNaturalist pools add the 10,000 iNaturalist images.}
\label{tab:ostta_main}
\begin{tabular}{l r r r r}\toprule
 & \multicolumn{2}{c}{no unknowns} & \multicolumn{2}{c}{iNaturalist unknowns} \\
\cmidrule(lr){2-3}\cmidrule(lr){4-5}
method & known acc. & known rej. ($\downarrow$) & known acc. & H-score \\ \midrule
ROSITA & 38.2 & 47.2 & 55.4 & 66.3 \\
UniEnt & 37.4 & 48.8 & 55.4 & 66.8 \\
ZS-NTTA & 57.2 & 23.2 & 56.6 & 63.1 \\
DDE & 48.6 & 29.5 & 59.6 & 70.7 \\
OpenXpert & 39.9 & 50.8 & 58.4 & 66.3 \\
NISP & 57.9 & 21.4 & 57.4 & 56.8 \\
\ourmethodshort{} & \textbf{76.7} & \textbf{0.0} & \textbf{74.8} & \textbf{78.6} \\
\bottomrule\end{tabular}
\vspace{-12pt}
\end{table}

\vspace{-8pt}
\paragraph{Ablation.}
A naive DINOv2 prototype classifier built from the same pseudo-labels, without screening, anchor adjustment, or the residual view, keeps $0.5$ and $1.6$ points at $\rho=1000$ and with $50\,\%$ absent and loses $5.3$ with $75\,\%$ unknown, against $3.5$, $4.6$, and $4.8$ for \ourmethodshort{} (Table~\ref{tab:ablation}). Removing the anchor ($\alpha_i=1$) costs $0.9$ to $1.8$ points, most under strong skew, and the residual view is worth $0.1$ to $1.7$ points. The rejection step rejects no image on the class-axis pools and changes nothing there, but with $75\,\%$ unknown it adds $1.8$ points on the known images alone, as unknown images are kept out of the prototypes.

\paragraph{Cost.}
On the 50,000 ImageNet images with batch size 1 on one RTX 4090, encoding takes nearly all of the time and screening, clustering and refinement $1.07$\,s in total, so \ourmethodshort{} costs about $7$\,ms per image more than the zero-shot inference it builds on and uses about a third of the GPU memory of SOTA (Table~\ref{tab:cost_main}).

%% file: sec/03_related_work.tex
\section{Related work}
\vspace{-4pt}

\paragraph{Test-time adaptation for VLMs.}
VLM adaptation methods include prompt tuning in TPT~\citep{shu2022test}, C-TPT~\citep{yoon2024c}, and DiffTPT~\citep{feng2023diverse}, reward-based updates in RLCF~\citep{zhao2023test}, and update-free view voting in ZERO~\citep{farina2024frustratingly}.
TDA~\citep{karmanov2024efficient}, DMN~\citep{zhang2024dual}, and BoostAdapter~\citep{zhang2024boostadapter} use test-feature caches, while GDA~\citep{wang2024hard}, FreeTTA~\citep{dai2025free}, DOTA~\citep{han2024dota}, ADAPT~\citep{zhang2025backpropagation}, and BCA~\citep{zhou2025bayesian} use statistical models.
OnZeta combines online label and proxy learning with a class-balancing constraint~\citep{qian2024online}.
ZLaP~\citep{stojnic2024label}, SCAP~\citep{zhang2025scap}, GTA-CLIP~\citep{saha2025generate}, and TransCLIP~\citep{zanella2024boosting} exploit relationships among unlabeled samples.
LAME performs joint output refinement within a batch~\citep{boudiaf2022parameter}.
TTA-VLM~\citep{sheng2025illusion} reports limited progress over early prompt tuning and less consistent gains on SigLIP~\citep{zhai2023sigmoid}.
\ourmethodshort{} complements these approaches with self-supervised prototype evidence and examines whether the resulting gains persist under changes in test-pool composition.

\vspace{-8pt}
\paragraph{Cross-model refinement with self-supervised features.}
DINOv2~\citep{oquab2023dinov2} provides visual representations complementary to VLM embeddings.
COSMIC integrates text, CLIP, and DINOv2 features through caches and clique-based graphs to mitigate noisy pseudo-labels~\citep{huang2025cosmic}.
SOTA combines foundation-model predictions through optimal transport with prescribed marginals and learned model weights~\citep{hu2026sota}.
Complementary representations alone, however, do not ensure robustness to changes in pool composition.
\ourmethodshort{} addresses this sensitivity by screening potentially unknown images and combining prototype predictions with a fixed anchor without prescribing class frequencies.
In our evaluation, it retains positive mean gains at the strongest tested level of each axis, where SOTA falls below zero-shot.

\vspace{-8pt}
\paragraph{Adaptation under non-standard test priors.}
StatA studies variable class coverage and non-i.i.d. batches, anchoring class statistics to text-encoder knowledge~\citep{zanella2025realistic}.
\citet{cao2025noisy} introduce zero-shot noisy test-time adaptation and propose AdaND to detect images outside the label set.
Our protocol examines class imbalance, absent classes, and open-set contamination individually and in compound settings, evaluating \ourmethodshort{} with one configuration across all datasets and compositions.

\paragraph{Open-set test-time adaptation.}
Open-set TTA methods detect unknown images while adapting on the known classes, and the compared methods decide membership from the scores of the test images rather than from a supplied unknown share or class prior. UniEnt~\citep{gao2024unified} separates likely known from likely unknown samples with a two-component mixture and applies opposite entropy objectives to the two groups. ROSITA~\citep{sreenivas2024efficient} estimates a threshold from recent scores and updates normalization layers from reliable feature banks. NISP~\citep{fengopen} combines Bayesian-mixture separation with a noise-resistant adapter. ProtoDCS~\citep{luo2026protodcs} optimizes prototype residuals over a frozen backbone and verifies samples with a mixture model. DDE~\citep{zhu2026dual} updates class-wise inclusion and exclusion statistics without training, and OpenXpert~\citep{li2026beyond} fits a two-component mixture to the scores of a whole target set and suppresses an estimated unknown subspace.

Our question is whether refinement gains persist as known-class frequencies, class presence and unknown contamination vary under one configuration. ProtoDCS examines changing known-to-unknown ratios and closed-set pools, and our protocol additionally controls the composition within the known classes. \ourmethodshort{} holds a once-formed anchor fixed while estimating auxiliary visual prototypes, lets anchor confidence set their total exponent and geometry divide it between two views without class quotas, and screens by cluster so that it need not reject any image. Tables~\ref{tab:openset} and~\ref{tab:ostta_main} show the resulting trade, low known false rejection and high known-image accuracy, while several open-set methods attain higher H-scores on the Places pools.

%% file: sec/06_conclusion.tex
\section{Conclusion}
\vspace{-4pt}

This paper studies VLM test-time refinement under unknown priors. Our evaluation shows that strong gains on the original pools do not ensure robustness to class imbalance, absent classes, or open-set pools. The strongest evaluated baseline falls below zero-shot in mean accuracy at the strongest tested level of each axis. We present \ourmethodshort{}, which pools prototype predictions from a self-supervised encoder with a selectively reweighted zero-shot anchor held fixed during refinement. It screens potentially unknown images before aggregation. In two-view pooling, anchor confidence sets the total prototype exponent, while geometric scores determine the relative view weights. With one fixed configuration on ImageNet and ten cross-domain datasets, \ourmethodshort{} matches the strongest baseline on the original pools and gains $7.7$ percentage points over zero-shot. It leads that baseline by about $8$ percentage points under the strongest class imbalance and absent classes, and it is the only evaluated method above zero-shot on every axis, on the known images for open-set pools. We release the pool construction, draws, and seeds so that robustness to unknown priors can be evaluated for any method. 
\vspace{-8pt}

%% file: sec/07_appendix.tex
\clearpage
\appendix

\renewcommand\thetable{\Alph{section}.\arabic{table}}
\renewcommand\thefigure{\Alph{section}.\arabic{figure}}

\renewcommand{\thealgorithm}{\thesection.\arabic{algorithm}}
\counterwithin{figure}{section}
\counterwithin{table}{section}
\counterwithin{equation}{section}
\counterwithin{algorithm}{section}

\newpage

\appendix
\section{Algorithm, constants, and design notes}
\label{app:rw_spec}
\label{app:rw_design}

Algorithm~\ref{alg:rw} and Table~\ref{tab:rw_constants} give the rule and its constants. $\overline H=-\sum_{i\in\mathcal I,c}p_{ic}\log\max(p_{ic},10^{-8})/(n\log C)$ is the mean normalized anchor entropy and $\nu_p=\exp H(\operatorname{hist}(\arg\max p))/C$ the class coverage after the anchor adjustment. Pools retaining at most ten images are returned unrefined.

\begin{algorithm}[h]
\caption{\ourmethodshort{} on an unlabeled pool}
\label{alg:rw}
\begin{algorithmic}[1]
\Require zero-shot $\{p_i^0\}$, VLM and refiner embeddings $\{u_i,f_i\}$, class names
\Ensure predictions $\widehat p$ and unknown set $\mathcal U$
\State $\widehat p\gets p^0$; compute $S$ (Eq.~\ref{eq:rw_score}) and $\mathcal U$ (Eq.~\ref{eq:rw_reject}); $\mathcal I\gets\{1,\ldots,N\}\setminus\mathcal U$
\If{$|\mathcal I|\le10$} \Return $(\widehat p,\mathcal U)$ \EndIf
\State Anchor $p$ on $\mathcal I$ (Eq.~\ref{eq:rw_anchor}); pseudo-labels $\widehat y_i=\arg\max_c p_{ic}$
\State Raw and residual views; margins $M_{\rm raw},M_{\rm res}$ and $\phi$
\State $q^{\rm raw}$: $L(\overline H)$ rounds of prototype refinement pooled with $p$ (Eq.~\ref{eq:rw_pool})
\State $q^{\rm res}$: one prototype refinement pooled with $p$ (Eq.~\ref{eq:rw_pool})
\If{$E=e_{\rm raw}+e_{\rm res}>0$}
  \State $\widehat p_{\mathcal I}\gets$ weighted geometric mean of $q^{\rm raw},q^{\rm res}$ (Section~\ref{sec:rw_combine})
\Else
  \State $\widehat p_{\mathcal I}\gets$ Eq.~(\ref{eq:rw_rescue}) if $\nu_p\ge\kappa_{\rm cov}$, else $p$
\EndIf
\State \Return $(\widehat p,\mathcal U)$
\end{algorithmic}
\end{algorithm}

\begin{table}[h]\centering\small\setlength{\tabcolsep}{5pt}
\caption{\textbf{Constants.} Values of the constants that Section~\ref{sec:method} leaves as symbols, shared across every dataset, backbone, and prior setting.}
\label{tab:rw_constants}
\begin{tabular}{l p{0.72\linewidth}}\toprule stage & constant \\ \midrule
negatives & bottom $30\,\%$ of nouns and of adjectives, $95$th-percentile similarity \\
rejection & $K=\min(10,N)$ clusters, veto $\gamma=0.7$ \\
geometry & $k=7$ removed directions \\
prototypes & temperature $\tau=0.03$; raw view: confidence $\theta=0.1$, $L(\overline H)=1,2,3$ rounds at entropy cutoffs $0.5$ and $0.7$; residual view: weight cutoff $\theta'=0.01$ \\
whitened view & coverage $\kappa_{\rm cov}=0.3$ \\
\bottomrule\end{tabular}\end{table}

\paragraph{Selection of the constants.} No constant was tuned against the class-imbalance or absent-class pools, and no constant was tuned on the ten cross-domain datasets. All selection used ImageNet. The number of negative groups ($G=100$) and the mining quantile ($0.95$) follow the released NegLabel configuration. The weight that combines the anchor with the prototypes and the fallback setting were selected with labels on the original ImageNet pool, the official validation split that is also our ImageNet test pool. The refinement itself never uses labels. The negative vocabulary fraction ($30\,\%$) was set by the trade-off between unknown detection and known false rejection on the ImageNet pools with Places unknowns and without unknowns, the only altered pools used for selection.

\paragraph{The cluster cut.}
Rejection is decided per cluster rather than per image. Accepting a cluster costs $\sum_{i\in\mathcal A}(1-S_i)$ and rejecting it costs $\sum_{i\in\mathcal A}S_i$, so a cluster is rejected when its mean score is below $\tfrac12$. A per-image cut, as in NegLabel, rejects several times more known images.

\paragraph{Prototype weights.}
The raw view uses hard weights and the residual view soft weights,
\begin{equation}
 w^{\rm raw}_{ic}=\mathbf 1\Big\{c=\arg\max_j q^{(\ell-1)}_{ij},\ \max_j q^{(\ell-1)}_{ij}\ge\theta\Big\},\qquad
 w^{\rm res}_{ic}\propto p_{ic}\,\mathbf 1\{p_{ic}\ge\theta'\},
 \label{eq:rw_weights}
\end{equation}
where the residual weights are normalized per image with $10^{-8}$ added to the sum.

\paragraph{The whitened expert.}
If both views show no structure ($E=0$) and the anchor predicts enough classes ($\nu_p\ge\kappa_{\rm cov}$), the refiner features are whitened with spherical shrinkage,
\begin{equation}
 \Sigma_{\rm sh}=\tfrac12\Sigma+\tfrac12\frac{\operatorname{tr}\Sigma}{d}I,\qquad
 f_i^{\rm wh}=\operatorname{unit}\!\left(\Sigma_{\rm sh}^{-1/2}(f_i-\overline f)\right).
 \label{eq:rw_white}
\end{equation}
Soft prototypes with the residual weights give a prediction $r_i^{\rm wh}$, which is pooled with the anchor twice,
\begin{equation}
 q_i^{\rm wh}\propto p_i^{1/2}(r_i^{\rm wh})^{1/2},\qquad
 \widehat p_i\propto p_i^{1/2}(q_i^{\rm wh})^{1/2}\propto p_i^{3/4}(r_i^{\rm wh})^{1/4},
 \label{eq:rw_rescue}
\end{equation}
so the whitened view gets a total weight of $\tfrac14$. Otherwise the output is $p$.

\paragraph{Numerical conventions.} The negatives are split into $G=100$ groups with shuffle seed $0$, cosine $k$-means runs $30$ updates from initialization seed $0$, and the histogram is smoothed with $\delta_h=0.01$. $\operatorname{unit}(v)=v/\max(\|v\|,10^{-12})$. A prototype is used only if its weight is positive and its norm exceeds $10^{-8}$. Classes with no weight keep zero prototypes and logits. The residual view is dropped if the within-class residual has rank at most $k$, and $\phi=1$ if $\operatorname{tr}(S_B)\le10^{-12}$. Logs and probabilities are floored at $10^{-8}$. The logit scale is 100 for CLIP and the native one for SigLIP. Negatives are mined with the prompts \emph{a photo of a [noun].} and \emph{a photo of a [adjective] object.}

\newpage
\section{Property of the pooling rule}
\label{app:rw_proofs}

\begin{proposition}[Geometric KL barycenter]
\label{prop:rw_kl}
Let $p^{(j)}$ be strictly positive categorical distributions and let $w_j\ge0$ with $\sum_jw_j=1$. Then
\[
 q^\star=\arg\min_{q\in\Delta_C}\sum_j w_j\mathrm{KL}(q\|p^{(j)})
 =\operatorname{normalize}\!\left(\prod_j(p^{(j)})^{w_j}\right)
\]
is the unique minimizer.
\end{proposition}
\begin{proof}
Put $a_c=\sum_jw_j\log p_c^{(j)}$ and $Z=\sum_ce^{a_c}$. The objective is $\sum_cq_c\log q_c-\sum_cq_ca_c=\mathrm{KL}(q\|q^\star)-\log Z$. Nonnegativity of KL proves uniqueness.
\end{proof}
Weights $(1-\alpha_i,\alpha_i)$ give Eq.~(\ref{eq:rw_pool}), $\omega_v$ the barycenter of Section~\ref{sec:rw_combine}, two weights of $\tfrac12$ Eq.~(\ref{eq:rw_rescue}), and $(\tfrac12,\tfrac12)$ on the uniform distribution and $\widetilde h$ the $\sqrt{\widetilde h}$ of Eq.~(\ref{eq:rw_anchor}). The result fixes the form of the combination, not its accuracy.

\newpage
\section{Evaluation protocol}
\label{app:protocol}
Pools are sampled without replacement from the test sets. Table~\ref{tab:protocol} gives the realized class-axis composition.

\begin{table}[h]\centering\scriptsize\setlength{\tabcolsep}{2.6pt}
\caption{\textbf{Realized pool composition.} Original pool size $N_d$, and per composition the entropy-effective class fraction with the head-to-tail ratio in parentheses. With at least one image per class, the ratio at $\rho=1000$ is capped by the largest class.}\label{tab:protocol}
\begin{tabular}{l r c c c c c c }\toprule dataset & $N_d$ & original & $\rho$ 10 & $\rho$ 100 & $\rho$ 1000 & 25\,\% absent & 50\,\% absent \\ \midrule
ImageNet & 50,000 & 1.00 (1) & 0.82 (10) & 0.56 (50) & 0.45 (50) & 0.75 (1) & 0.50 (1) \\
Caltech101 & 2,465 & 0.66 (27) & 0.67 (27) & 0.58 (120) & 0.41 (240) & 0.49 (26) & 0.33 (24) \\
Pets & 3,669 & 1.00 (1) & 0.82 (10) & 0.55 (100) & 0.40 (100) & 0.76 (1) & 0.49 (1) \\
Cars & 8,041 & 0.99 (3) & 0.85 (10) & 0.58 (68) & 0.44 (68) & 0.75 (3) & 0.50 (2) \\
Flowers102 & 2,463 & 0.88 (6) & 0.86 (10) & 0.57 (77) & 0.43 (77) & 0.66 (6) & 0.44 (6) \\
Food101 & 30,300 & 1.00 (1) & 0.82 (10) & 0.55 (100) & 0.39 (300) & 0.75 (1) & 0.50 (1) \\
Aircraft & 3,333 & 1.00 (1) & 0.82 (11) & 0.57 (34) & 0.47 (34) & 0.75 (1) & 0.50 (1) \\
SUN397 & 19,850 & 1.00 (1) & 0.82 (10) & 0.56 (50) & 0.45 (50) & 0.75 (1) & 0.50 (1) \\
DTD & 1,692 & 1.00 (1) & 0.82 (9) & 0.56 (36) & 0.46 (36) & 0.74 (1) & 0.51 (1) \\
EuroSAT & 8,100 & 0.99 (2) & 0.79 (10) & 0.52 (100) & 0.36 (900) & 0.79 (1) & 0.50 (1) \\
UCF101 & 3,783 & 0.99 (2) & 0.82 (10) & 0.56 (49) & 0.45 (49) & 0.74 (2) & 0.49 (2) \\
\bottomrule\end{tabular}\end{table}

\newpage
\section{Which mechanism fails where}
\label{app:mechanisms}

Failures follow the mechanism (Table~\ref{tab:mechanisms}). Class-marginal constraints (TransCLIP, SOTA, OnZeta) collapse under long tails and absent classes. Stored or propagated pool statistics (ADAPT, COSMIC, ZLaP, CLIP prototypes) fall below zero-shot on every altered axis. Light re-estimation (GDA, StatA, LAME) is stable on the class axes but fails with 75\,\% unknown. Only \ourmethodshort{} stays above zero-shot everywhere, on the known images for open-set pools. Our rejection step alone leaves the class-axis pools unchanged and costs $0.5$ points on the known images, so the gain of \ourmethodshort{} on the known images comes from refinement, while most of its gain over all images comes from rejection.

\begin{table}[h]\centering\small\setlength{\tabcolsep}{4pt}
\caption{\textbf{Which mechanism fails where.} Accuracy change over zero-shot (pp), mean over the eleven datasets, on the original pool and at the strongest level of each axis, computed before rounding. Shaded cells are below zero-shot.}
\label{tab:mechanisms}
\begin{tabular}{l l r r r r r }\toprule & & & & & \multicolumn{2}{c}{75\,\% unknown} \\ \cmidrule(lr){6-7} mechanism & method & original & $\rho=1000$ & 50\,\% absent & known images & all images \\ \midrule
\multirow{4}{*}{\shortstack[l]{class-marginal\\constraint}} & TransCLIP & +3.0 & \cellcolor{gray!18}-2.3 & \cellcolor{gray!18}-0.6 & \cellcolor{gray!18}-8.8 & \cellcolor{gray!18}-2.2 \\
 & SOTA (CLIP features) & +2.1 & \cellcolor{gray!18}-5.6 & \cellcolor{gray!18}-4.1 & \cellcolor{gray!18}-4.3 & \cellcolor{gray!18}-1.1 \\
 & SOTA & +6.8 & \cellcolor{gray!18}-4.6 & \cellcolor{gray!18}-3.2 & \cellcolor{gray!18}-7.5 & \cellcolor{gray!18}-1.9 \\
 & OnZeta & \cellcolor{gray!18}-0.4 & \cellcolor{gray!18}-17.4 & \cellcolor{gray!18}-13.8 & -- & -- \\
\midrule
\multirow{4}{*}{\shortstack[l]{pool statistics\\or caches}} & ADAPT & +2.5 & \cellcolor{gray!18}-3.3 & \cellcolor{gray!18}-1.9 & \cellcolor{gray!18}-8.8 & \cellcolor{gray!18}-2.2 \\
& COSMIC & +2.2 & \cellcolor{gray!18}-1.4 & \cellcolor{gray!18}-0.3 & \cellcolor{gray!18}-2.4 & \cellcolor{gray!18}-0.6 \\
 & CLIP prototypes & \cellcolor{gray!18}-0.3 & \cellcolor{gray!18}-1.9 & \cellcolor{gray!18}-1.4 & \cellcolor{gray!18}-22.0 & \cellcolor{gray!18}-5.5 \\
 & ZLaP & \cellcolor{gray!18}-0.2 & \cellcolor{gray!18}-9.6 & \cellcolor{gray!18}-6.5 & \cellcolor{gray!18}-3.6 & \cellcolor{gray!18}-0.9 \\
\midrule
\multirow{3}{*}{\shortstack[l]{light\\re-estimation}} & GDA & +2.6 & +0.8 & +1.4 & \cellcolor{gray!18}-4.2 & \cellcolor{gray!18}-1.0 \\
 & StatA & +2.3 & +0.3 & +1.7 & \cellcolor{gray!18}-10.0 & \cellcolor{gray!18}-2.5 \\
 & LAME & +0.2 & +2.4 & +2.6 & \cellcolor{gray!18}-0.8 & \cellcolor{gray!18}-0.2 \\
\midrule
\shortstack[l]{prototypes\\with rejection} & \textbf{\ourmethodshort{}} & +7.7 & +3.5 & +4.6 & +4.8 & +53.2 \\
\bottomrule\end{tabular}\end{table}

Replacing only SOTA's uniform marginal by $\widetilde h$ recovers most of its loss under long tails and absent classes (Table~\ref{tab:sota_marginal}), so the marginal accounts for most of the collapse. The repair costs $0.8$ points on the original pool and still trails \ourmethodshort{} on every pool.
\begin{table}[h]\centering\small\setlength{\tabcolsep}{5pt}
\caption{\textbf{SOTA with its uniform marginal replaced by the smoothed histogram $\widetilde h$.} Mean accuracy (\%) over the eleven datasets on the pools of Tables~\ref{tab:imbalance} and~\ref{tab:absent}.}
\label{tab:sota_marginal}
\begin{tabular}{l r r r r r r }\toprule method & original & $\rho=10$ & $\rho=100$ & $\rho=1000$ & 25\,\% absent & 50\,\% absent \\ \midrule
zero-shot & 68.8 & 69.3 & 69.8 & 69.5 & 69.0 & 68.7 \\
SOTA (uniform marginal, released) & 75.6 & 73.8 & 68.8 & 64.9 & 71.5 & 65.5 \\
SOTA (marginal $\widetilde h$) & 74.8 & 73.5 & 70.8 & 69.1 & 72.8 & 70.0 \\
\textbf{\ourmethodshort{}} & 76.5 & 75.9 & 74.0 & 73.0 & 75.6 & 73.3 \\
\bottomrule\end{tabular}\end{table}

\newpage
\section{Other backbones and ImageNet variants}
\label{app:backbones}
\label{app:variants}

With SigLIP and SigLIP2 and unchanged constants, SOTA leads by $0.3$ to $1.0$ points on the original and $\rho=10$ pools, and \ourmethodshort{} leads on every other pool, where SOTA falls below zero-shot at the strongest level of each axis (Table~\ref{tab:siglip}). On the ImageNet variants, \ourmethodshort{} leads on every dataset and pool (Table~\ref{tab:variants}).

\begin{table}[h]\centering\small\setlength{\tabcolsep}{5pt}
\caption{\textbf{Other backbones.} Accuracy (\%), mean over the eleven datasets, with SigLIP-B/16 and SigLIP2-B/16 in place of CLIP and the same DINOv2-L refiner and constants.}
\label{tab:siglip}
\begin{tabular}{l r r r r r r}\toprule & \multicolumn{3}{c}{SigLIP-B/16} & \multicolumn{3}{c}{SigLIP2-B/16} \\ \cmidrule(lr){2-4}\cmidrule(lr){5-7} pool & zero-shot & SOTA & \ourmethodshort{} & zero-shot & SOTA & \ourmethodshort{} \\ \midrule
original & 74.0 & \textbf{79.8} & 78.8 & 75.8 & \textbf{81.4} & 80.7 \\
$\rho=10$ & 74.0 & \textbf{78.1} & 77.8 & 76.1 & \textbf{80.0} & 79.7 \\
$\rho=100$ & 74.1 & 75.3 & \textbf{76.4} & 76.4 & 76.2 & \textbf{78.6} \\
$\rho=1000$ & 74.0 & 73.4 & \textbf{75.8} & 75.4 & 74.2 & \textbf{77.2} \\
25\,\% absent & 74.2 & 76.5 & \textbf{77.9} & 75.9 & 78.2 & \textbf{79.8} \\
50\,\% absent & 74.1 & 72.4 & \textbf{76.2} & 75.4 & 73.0 & \textbf{77.5} \\
\midrule
25\,\% unknown, known images & 74.0 & 75.9 & \textbf{77.1} & 75.8 & 76.4 & \textbf{78.0} \\
50\,\% unknown, known images & 74.0 & 72.8 & \textbf{76.6} & 75.8 & 72.5 & \textbf{77.6} \\
75\,\% unknown, known images & 74.0 & 67.1 & \textbf{76.5} & 75.8 & 66.9 & \textbf{77.1} \\
\midrule
25\,\% unknown, all images & 55.5 & 56.9 & \textbf{74.4} & 56.8 & 57.3 & \textbf{75.6} \\
50\,\% unknown, all images & 37.0 & 36.4 & \textbf{74.2} & 37.9 & 36.3 & \textbf{75.1} \\
75\,\% unknown, all images & 18.5 & 16.8 & \textbf{74.8} & 18.9 & 16.7 & \textbf{76.1} \\
\bottomrule\end{tabular}\end{table}

\begin{table}[h]\centering\small\setlength{\tabcolsep}{5pt}
\caption{\textbf{ImageNet variants.} Accuracy (\%) with CLIP ViT-B/16, the same DINOv2-L refiner, and the same constants.}
\label{tab:variants}
\begin{tabular}{l l r r r r r}\toprule pool & method & IN-A & IN-V2 & IN-R & IN-Sketch & mean \\ \midrule
\multirow{3}{*}{original} & zero-shot & 57.8 & 64.3 & 80.8 & 50.9 & 63.4 \\
 & SOTA & 70.6 & 72.1 & 84.8 & 64.5 & 73.0 \\
 & \ourmethodshort{} & \textbf{76.8} & \textbf{73.6} & \textbf{89.3} & \textbf{66.2} & \textbf{76.5} \\
\midrule
\multirow{3}{*}{$\rho=10$} & zero-shot & 57.6 & 64.4 & 81.1 & 50.0 & 63.3 \\
 & SOTA & 70.5 & 69.0 & 84.8 & 61.8 & 71.5 \\
 & \ourmethodshort{} & \textbf{76.5} & \textbf{70.6} & \textbf{89.4} & \textbf{63.5} & \textbf{75.0} \\
\midrule
\multirow{3}{*}{$\rho=100$} & zero-shot & 58.5 & 64.1 & 83.0 & 49.5 & 63.8 \\
 & SOTA & 70.1 & 66.7 & 82.7 & 56.2 & 68.9 \\
 & \ourmethodshort{} & \textbf{77.6} & \textbf{68.4} & \textbf{89.2} & \textbf{60.2} & \textbf{73.9} \\
\midrule
\multirow{3}{*}{$\rho=1000$} & zero-shot & 60.1 & 64.7 & 84.0 & 50.4 & 64.8 \\
 & SOTA & 69.8 & 66.5 & 80.1 & 53.7 & 67.5 \\
 & \ourmethodshort{} & \textbf{78.6} & \textbf{68.0} & \textbf{90.3} & \textbf{59.1} & \textbf{74.0} \\
\midrule
\multirow{3}{*}{25\,\% absent} & zero-shot & 57.5 & 64.5 & 80.8 & 50.8 & 63.4 \\
 & SOTA & 67.2 & 69.5 & 81.5 & 62.5 & 70.2 \\
 & \ourmethodshort{} & \textbf{74.8} & \textbf{72.6} & \textbf{87.5} & \textbf{65.1} & \textbf{75.0} \\
\midrule
\multirow{3}{*}{50\,\% absent} & zero-shot & 57.3 & 64.1 & 80.6 & 50.5 & 63.1 \\
 & SOTA & 62.0 & 64.8 & 77.5 & 57.8 & 65.5 \\
 & \ourmethodshort{} & \textbf{71.5} & \textbf{70.2} & \textbf{85.2} & \textbf{62.8} & \textbf{72.4} \\
\bottomrule\end{tabular}\end{table}

\newpage
\section{Sensitivity to the constants}
\label{app:ablation}
\label{app:rw_weighting}

Most constants change accuracy only marginally (Table~\ref{tab:sensitivity}). The exceptions are the anchor trigger, which matters only under strong skew, the whitened view, mainly on the original pool, and the rejection thresholds, which affect only the open-set column.

\begin{table}[h]\centering\small\setlength{\tabcolsep}{5pt}
\caption{\textbf{Sensitivity to the constants.} Change in mean accuracy (pp) when one constant is moved and the rest are fixed. The $75\,\%$ unknown column scores all images with the unknown images as one extra class.}
\label{tab:sensitivity}
\begin{tabular}{l l r r r r }\toprule constant (paper value) & set to & original & $\rho=1000$ & 50\,\% absent & 75\,\% unknown \\ \midrule
residual directions $k=7$ & 3 & -0.2 & 0.0& +0.1 & 0.0\\
 & 15 & -0.2 & -0.2 & -0.3 & 0.0\\
anchor exponent $\eta=\tfrac12$ & 0.25 & 0.0& -0.2 & 0.0& 0.0\\
 & 1.0 & 0.0& +0.2 & 0.0& 0.0\\
anchor trigger $\nu_0<\tfrac12$ & $\tfrac13$ & 0.0& -1.0 & 0.0& 0.0\\
 & $\tfrac23$ & 0.0& +0.9 & +0.9 & 0.0\\
exponent band $[\tfrac14,\tfrac34]$ & $[0,1]$ & -0.2 & -0.1 & 0.0& 0.0\\
 & fixed $\tfrac12$ & 0.0& -0.1 & -0.1 & 0.0\\
entropy cutoffs $0.5/0.7$ & $0.4/0.6$ & 0.0& 0.0& +0.1 & -0.1 \\
 & $0.6/0.8$ & -0.1 & 0.0& 0.0& 0.0\\
residual cutoff $\theta'=0.01$ & 0.005 & 0.0& 0.0& 0.0& 0.0\\
 & 0.02 & 0.0& 0.0& 0.0& 0.0\\
temperature $\tau=0.03$ & 0.02 & +0.2 & -0.1 & 0.0& 0.0\\
 & 0.05 & -0.4 & +0.1 & -0.1 & 0.0\\
confidence cutoff $\theta=0.1$ & 0.05 & 0.0& 0.0& 0.0& 0.0\\
 & 0.2 & 0.0& 0.0& +0.1 & 0.0\\
whitened coverage $\kappa_{\rm cov}=0.3$ & 0.2 & 0.0& 0.0& 0.0& 0.0\\
 & 0.5 & 0.0& 0.0& 0.0& 0.0\\
whitened weight $\tfrac14$ & none & -0.8 & 0.0& -0.5 & -0.2 \\
 & 0.25 & -0.3 & 0.0& -0.1 & -0.1 \\
 & 0.75 & +0.1 & 0.0& 0.0& 0.0\\
shrinkage $\tfrac12$ & 0.25 & 0.0& 0.0& 0.0& 0.0\\
 & 0.75 & -0.1 & 0.0& 0.0& 0.0\\
vocabulary fraction $30\,\%$ & 0.15 & 0.0& 0.0& 0.0& -7.9 \\
 & 0.45 & 0.0& 0.0& 0.0& +2.7 \\
clusters $K=10$ & 5 & 0.0& 0.0& 0.0& +0.3 \\
 & 20 & 0.0& 0.0& 0.0& +0.1 \\
cut $\tfrac12$ & 0.4 & 0.0& 0.0& 0.0& -9.9 \\
 & 0.6 & 0.0& 0.0& 0.0& +3.7 \\
veto $\gamma=0.7$ & 0.6 & 0.0& 0.0& 0.0& -1.8 \\
 & 0.8 & 0.0& 0.0& 0.0& +1.5 \\
\bottomrule\end{tabular}\end{table}

\newpage
\section{Rejection, detection, and compound pools}
\label{app:robustness}
\label{app:perdataset}
\label{app:zsntta}

On the Places pools, the rejection step recalls most unknown images while rejecting almost no known ones, whereas ZS-NTTA reaches the same recall by rejecting about a fifth to a quarter of them (Table~\ref{tab:detect}). Per-dataset accuracy over all images is in Table~\ref{tab:openset_all}. Giving every method our rejection step raises it by $15$ to $54$ points over all images, and \ourmethodshort{} still leads the best of them (Table~\ref{tab:openset_plugin}). The lead comes from the known images.

\begin{table}[h]\centering\small\setlength{\tabcolsep}{4pt}
\caption{\textbf{Unknown and known images} on the pools: unknown recall, known images rejected (rej.), and known accuracy (acc.). Methods without rejection have zero recall.}
\label{tab:detect}
\begin{tabular}{l rrr rrr rrr}\toprule
 & \multicolumn{3}{c}{25\,\% unknown} & \multicolumn{3}{c}{50\,\% unknown} & \multicolumn{3}{c}{75\,\% unknown} \\
\cmidrule(lr){2-4}\cmidrule(lr){5-7}\cmidrule(lr){8-10}
method & recall & rej. & acc. & recall & rej. & acc. & recall & rej. & acc. \\ \midrule
ZS-NTTA & 59.7 & 25.8 & 57.8 & 64.3 & 24.4 & 57.8 & 68.9 & 18.9 & 59.8 \\
\ourmethodshort{} & 60.3 & 0.2 & 75.4 & 65.0 & 0.4 & 74.9 & 69.3 & 0.9 & 73.6 \\
\bottomrule\end{tabular}\end{table}

\begin{table}[h]\centering\scriptsize\setlength{\tabcolsep}{4pt}
\caption{\textbf{Open-set.} Accuracy (\%) over all images when Places images form 25, 50, or 75\,\% of the pool, with the unknown images as one extra class. A known image is correct only if it receives its label and is not rejected, and an unknown image only if it is rejected.}
\vspace{-0.2cm}
\label{tab:openset_all}
\begin{tabular}{l l r r r r r r r r r r r r }\toprule
pool & method & IN & Cal & Pets & Cars & Flow & Food & Airc & SUN & DTD & Euro & UCF & mean \\ \midrule
\multirow{8}{*}{25\,\% unknown} & zero-shot & 52.8 & 71.2 & 68.2 & 51.0 & 55.0 & 64.4 & 22.8 & 48.2 & 41.0 & 39.1 & 54.0 & 51.6 \\
 & TransCLIP & 52.3 & 68.7 & 65.7 & 48.4 & 58.4 & 59.7 & 19.9 & 50.3 & 40.4 & 26.9 & 52.7 & 49.4 \\
 & GDA & 52.8 & 71.1 & 67.8 & 50.7 & 57.6 & 64.3 & 22.4 & 49.8 & 43.2 & 43.6 & 54.4 & 52.5 \\
 & StatA & 52.4 & 70.2 & 65.6 & 47.2 & 56.7 & 63.9 & 20.4 & 50.3 & 43.0 & 40.5 & 52.9 & 51.2 \\
 & ZS-NTTA & 54.7 & \textbf{84.5} & 89.6 & 71.5 & 66.3 & 84.9 & 12.9 & 48.4 & 44.2 & 16.9 & 66.8 & 58.3 \\
 & COSMIC & 51.4 & 70.1 & 69.6 & 49.7 & 59.9 & 63.8 & 21.1 & 47.1 & 41.5 & 35.3 & 54.6 & 51.3 \\
 & SOTA & 55.9 & 71.0 & 68.6 & 53.5 & 61.6 & 64.5 & 19.8 & 52.7 & 39.9 & 42.7 & 57.3 & 53.4 \\
 & \ourmethodshort{} & \textbf{71.7} & 82.9 & \textbf{93.7} & \textbf{79.7} & \textbf{82.3} & \textbf{89.8} & \textbf{52.4} & \textbf{53.3} & \textbf{57.8} & \textbf{48.6} & \textbf{75.9} & \textbf{71.7} \\
\midrule
\multirow{8}{*}{50\,\% unknown} & zero-shot & 35.2 & 47.5 & 45.4 & 34.0 & 36.7 & 42.9 & 15.2 & 32.1 & 27.3 & 26.0 & 36.0 & 34.4 \\
 & TransCLIP & 34.3 & 44.7 & 42.0 & 32.2 & 37.9 & 37.0 & 13.3 & 33.0 & 27.0 & 15.6 & 33.9 & 31.9 \\
 & GDA & 34.9 & 46.9 & 44.0 & 32.1 & 37.5 & 42.3 & 13.7 & 33.2 & 28.7 & 28.6 & 35.4 & 34.3 \\
 & StatA & 34.7 & 46.4 & 42.0 & 28.6 & 35.5 & 41.9 & 12.8 & 33.3 & 26.5 & 20.4 & 34.4 & 32.4 \\
 & ZS-NTTA & 48.1 & \textbf{85.9} & 92.7 & 81.0 & 73.6 & 89.6 & 19.7 & \textbf{38.1} & 56.5 & 9.0 & \textbf{77.5} & 61.1 \\
 & COSMIC & 34.3 & 46.8 & 46.1 & 33.0 & 39.6 & 42.5 & 14.0 & 31.4 & 27.5 & 18.5 & 35.9 & 33.6 \\
 & SOTA & 37.1 & 46.6 & 43.5 & 33.5 & 40.4 & 41.9 & 11.3 & 34.6 & 24.3 & 20.6 & 36.2 & 33.6 \\
 & \ourmethodshort{} & \textbf{73.1} & 76.0 & \textbf{93.5} & \textbf{84.8} & \textbf{80.6} & \textbf{92.1} & \textbf{67.2} & 35.4 & \textbf{59.3} & \textbf{32.6} & 74.8 & \textbf{69.9} \\
\midrule
\multirow{8}{*}{75\,\% unknown} & zero-shot & 17.6 & 23.7 & 22.7 & 17.0 & 18.3 & 21.5 & 7.6 & 16.1 & 13.7 & 13.0 & 18.0 & 17.2 \\
 & TransCLIP & 16.6 & 21.6 & 18.7 & 15.8 & 17.7 & 15.6 & 6.7 & 16.0 & 12.6 & 6.6 & 16.7 & 15.0 \\
 & GDA & 17.1 & 22.9 & 19.0 & 14.0 & 17.8 & 19.9 & 5.8 & 16.4 & 13.8 & 13.8 & 17.1 & 16.2 \\
 & StatA & 17.2 & 22.8 & 17.1 & 12.3 & 17.0 & 19.6 & 5.4 & 16.4 & 12.6 & 5.6 & 15.8 & 14.7 \\
 & ZS-NTTA & 59.6 & \textbf{88.4} & \textbf{94.7} & 89.8 & 72.9 & 92.8 & 53.9 & \textbf{21.8} & \textbf{68.4} & 6.1 & \textbf{84.4} & 66.6 \\
 & COSMIC & 17.1 & 23.4 & 22.8 & 16.5 & 19.6 & 21.3 & 6.9 & 15.7 & 13.7 & 8.0 & 17.7 & 16.6 \\
 & SOTA & 18.3 & 23.1 & 20.0 & 14.4 & 19.5 & 20.0 & 4.6 & 16.7 & 10.1 & 5.5 & 16.6 & 15.3 \\
 & \ourmethodshort{} & \textbf{71.3} & 76.6 & 92.7 & \textbf{90.2} & \textbf{84.4} & \textbf{94.8} & \textbf{82.5} & 17.9 & 68.1 & \textbf{19.5} & 76.0 & \textbf{70.4} \\
\bottomrule
\end{tabular}
\end{table}

On compound pools, SOTA falls below zero-shot while \ourmethodshort{} gains on every combination (Table~\ref{tab:compound}). With iNaturalist unknowns, the rejection step recalls most unknown images at a similarly low known-rejection rate (Table~\ref{tab:inat}).

\begin{table}[tb]\centering\small\setlength{\tabcolsep}{4pt}
\caption{\textbf{The same rejection step for every method.} Accuracy (\%) over all images on the pools of Table~\ref{tab:openset_all}, without and with our rejection step, mean over the eleven datasets. Known-image accuracy is in parentheses.}
\label{tab:openset_plugin}
\begin{tabular}{l rr rr rr}\toprule
 & \multicolumn{2}{c}{25\,\% unknown} & \multicolumn{2}{c}{50\,\% unknown} & \multicolumn{2}{c}{75\,\% unknown} \\
\cmidrule(lr){2-3}\cmidrule(lr){4-5}\cmidrule(lr){6-7}
method & w/o step & + step & w/o step & + step & w/o step & + step \\ \midrule
zero-shot & 51.6 (68.8) & 66.6 (68.7) & 34.4 (68.8) & 66.8 (68.5) & 17.2 (68.8) & 69.0 (68.3) \\
TransCLIP & 49.4 (65.9) & 65.2 (66.8) & 31.9 (63.8) & 65.4 (65.8) & 15.0 (59.9) & 68.0 (64.2) \\
GDA & 52.5 (70.0) & 68.0 (70.6) & 34.3 (68.6) & 67.6 (70.2) & 16.2 (64.6) & 69.3 (69.3) \\
StatA & 51.2 (68.3) & 67.1 (69.4) & 32.4 (64.8) & 66.2 (67.5) & 14.7 (58.8) & 68.3 (65.3) \\
SOTA & 53.4 (71.2) & 69.6 (72.7) & 33.6 (67.3) & 67.5 (70.0) & 15.3 (61.4) & 68.8 (67.1) \\
\ourmethodshort{} & 56.3 (75.1) & \textbf{71.7} (75.4) & 37.1 (74.2) & \textbf{69.9} (74.9) & 17.9 (71.8) & \textbf{70.4} (73.6) \\
\bottomrule\end{tabular}\end{table}

\begin{table}[tb]\centering\small\setlength{\tabcolsep}{5pt}
\caption{\textbf{Compound priors.} Accuracy (\%) with 50\,\% absent classes, $\rho=100$, and 50\,\% unknown images combined. Pools with unknown images are scored over all images as in Table~\ref{tab:openset_all}.}
\label{tab:compound}
\begin{tabular}{l r r r }\toprule method & \shortstack[r]{$\rho=100$ and\\50\,\% absent} & \shortstack[r]{$\rho=100$ and\\50\,\% unknown} & \shortstack[r]{$\rho=100$, 50\,\% absent,\\and 50\,\% unknown} \\ \midrule
zero-shot & 69.0 & 34.7 & 34.5 \\
TransCLIP & 60.3 & 32.4 & 31.4 \\
GDA & 69.5 & 35.0 & 35.2 \\
StatA & 69.4 & 34.2 & 35.0 \\
SOTA & 57.4 & 34.1 & 31.7 \\
\ourmethodshort{} w/o rejection & 73.2 & 36.9 & 36.3 \\
\textbf{\ourmethodshort{}} & 73.2 & 69.8 & 68.9 \\
\bottomrule\end{tabular}\end{table}

\begin{table}[tb]\centering\small\setlength{\tabcolsep}{5pt}
\caption{\textbf{iNaturalist as the unknown source.} Accuracy (\%) over all images, as in Table~\ref{tab:openset_all}, with Places replaced by iNaturalist.}
\label{tab:inat}
\begin{tabular}{l r r }\toprule method & 50\,\% unknown & 75\,\% unknown \\ \midrule
zero-shot & 34.4 & 17.2 \\
TransCLIP & 32.7 & 15.6 \\
GDA & 34.5 & 16.4 \\
StatA & 32.2 & 15.0 \\
SOTA & 33.8 & 15.2 \\
\ourmethodshort{} w/o rejection & 36.6 & 17.6 \\
\textbf{\ourmethodshort{}} & 81.5 & 86.4 \\
\midrule unknown recall (\%) & 87.7 & 90.2 \\
known rejected (\%) & 0.68 & 1.18 \\
\bottomrule\end{tabular}\end{table}